\pdfoutput=1
\documentclass[11pt]{article}
\PassOptionsToPackage{table}{xcolor}
\usepackage[preprint]{acl}
\usepackage{times}
\usepackage{xspace}
\usepackage{graphicx}
\usepackage{amsmath}
\usepackage{amssymb}
\usepackage{booktabs}
\usepackage{subcaption}
\usepackage{enumitem}
\usepackage[T1]{fontenc}
\usepackage[utf8]{inputenc}
\usepackage{latexsym}
\usepackage{microtype}
\usepackage{inconsolata}
\usepackage{capt-of}
\usepackage{nicefrac}
\usepackage{pifont}
\usepackage{multirow}
\usepackage{tabularx}
\newcolumntype{C}{>{\centering\arraybackslash}X}
\usepackage{makecell}
\usepackage{array}
\usepackage{longtable}
\usepackage{algorithm}
\usepackage{algpseudocode}
\usepackage{float}
\usepackage{marvosym}
\usepackage{wrapfig}
\usepackage{fontawesome}
\usepackage{listings}
\usepackage[most]{tcolorbox}
\graphicspath{{figure/}}

\definecolor{ggreen}{rgb}{0.0, 0.6, 0.0}
\definecolor{rred}{rgb}{0.75, 0.0, 0.0}
\definecolor{bblue}{rgb}{0.13, 0.67, 0.8}

\definecolor{BoxBackground}{RGB}{240, 240, 240} 

\definecolor{BoxFrame}{RGB}{0, 0, 0} 
\definecolor{TitleBackground}{RGB}{0, 0, 0} 
\definecolor{TitleText}{RGB}{255, 255, 255} 
\definecolor{deepgreen}{RGB}{0,100,0}
\definecolor{deepred}{RGB}{199, 0, 0}
\tcbset{
  academicbox/.style={
    boxsep=5pt,
    left=2pt,
    right=2pt,
    bottom=0.5pt,
    boxrule=0.5pt,
    colback=BoxBackground,
    colframe=BoxFrame,
    colbacktitle=TitleBackground,
    coltitle=TitleText,
    enhanced,
    attach boxed title to top left={yshift=-0.1in,xshift=0.1in},
    boxed title style={boxrule=0pt,colframe=white},
    title={#1},
  }
}

\newtcolorbox{AcademicBox}[1][]{academicbox=#1}
\definecolor{SoftBlue}{RGB}{135, 206, 250}  
\definecolor{SoftOrange}{RGB}{255, 224, 178} 
\definecolor{SoftGreen}{RGB}{144, 238, 144}  
\definecolor{CorrectGreen}{RGB}{76, 175, 80} 
\definecolor{ErrorRed}{RGB}{211, 47, 47}

\definecolor{linkblue}{rgb}{0.0,0.2,0.6}
\hypersetup{
  colorlinks=true,
  allcolors=linkblue,
  pdftitle={SEAMS: Harness Self-Evolution with Adaptive Modification Scope},
  pdfsubject={Harness self-evolution with adaptive modification scope}
}

\title{SEAMS: Harness Self-Evolution with Adaptive Modification Scope}

\author{
\begin{tabular}{c}
Xiaoyang Weng$^{1}$\thanks{\; Equal contribution.},\quad Baibei Ji$^{1}$\footnotemark[1],\quad Juntao Li$^{1}$\thanks{\; Corresponding author.} \\[4pt]
$^{1}$Soochow University \\[2pt]
\texttt{\{xyweng35, bbji\}@stu.suda.edu.cn},\quad \texttt{ljt@suda.edu.cn} \\[8pt]
\textbf{\texttt{\faGithub~Code: \textcolor{violet}{\url{https://github.com/7Spike35/SEAMS}}}}
\end{tabular}
}

\begin{document}
\raggedbottom
\maketitle

\begin{abstract}
An agent harness orchestrates prompts, tools, memory, and execution logic, making it a key determinant of task performance---yet also difficult to optimize. Harness self-evolution automates this optimization through execution feedback, but a fixed, predefined modification scope can easily exceed the evolver's capabilities or restrict its ability to explore new opportunities as the harness evolves. To address this limitation, we propose SEAMS (Self-Evolution with Adaptive Modification Scope), which jointly evolves the harness and its modification scope. SEAMS proceeds through three stages: 1) \emph{atomic decomposition} defines fine-grained editable targets; 2) \emph{initial probe} selects an initial modification scope through independent probes; and 3) \emph{scope-adaptive self-evolution} freezes or unfreezes components in response to editing feedback and repair needs. Across three backbone models, SEAMS improves Terminal-Bench 2.1 Pass@1 by 3.37--4.49 percentage points over the strongest evaluated baseline, maintains its advantage under matched optimization token budgets, and yields more stable evolution trajectories. Without further adaptation, the evolved harnesses also outperform all evaluated baselines on out-of-distribution SWE-bench Verified tasks.
\end{abstract}
\section{Introduction}
\label{section:introduction}

\begin{figure}[t]
    \centering
    \vspace{-0.5em}
    \graphicspath{{figure/}}
    \includegraphics[width=\columnwidth]{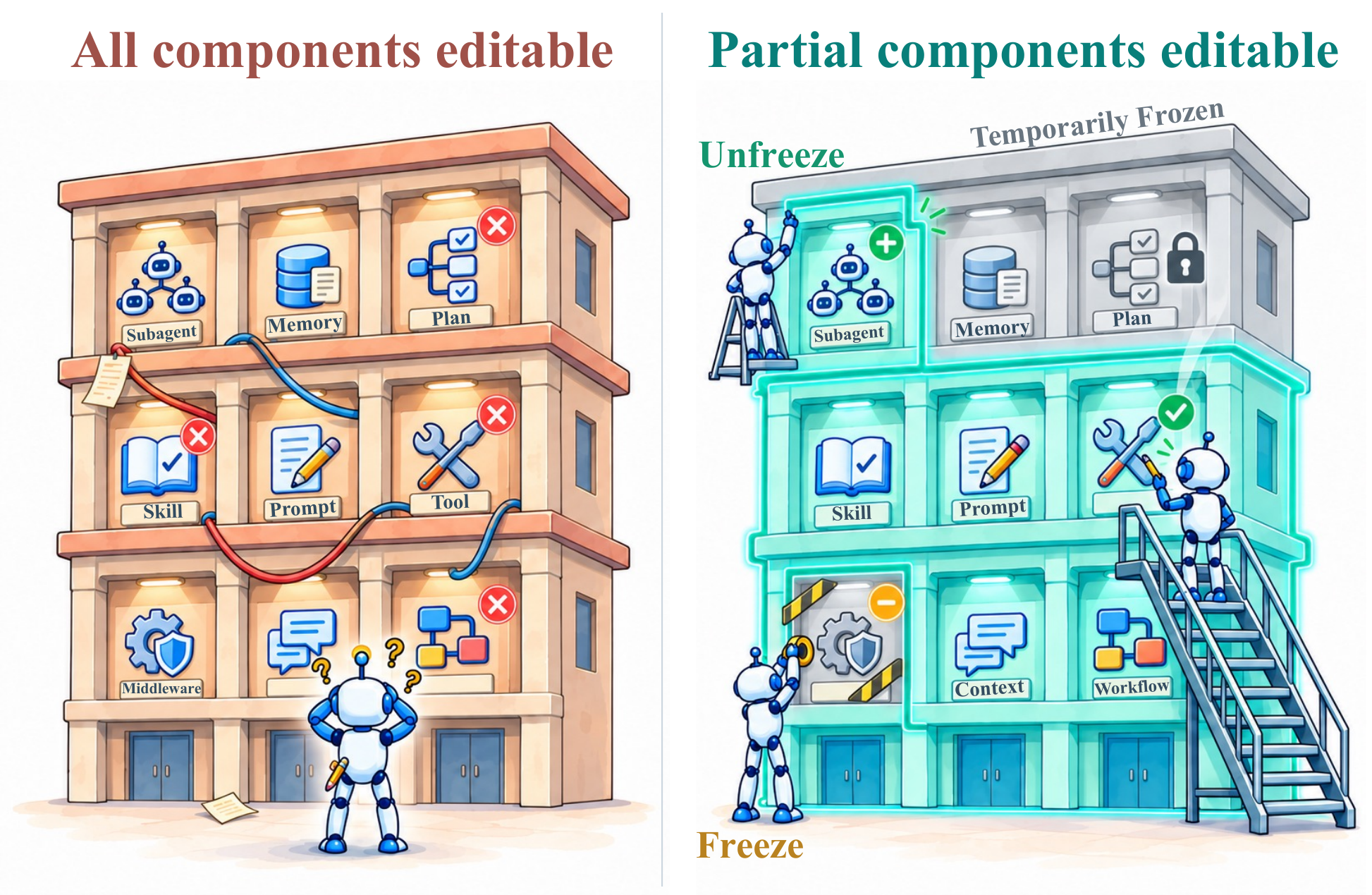}
    \caption{\textbf{Harness self-evolution with and without adaptive modification scope.} Left: Unrestricted editing could exceed the model's modification capabilities and introduce harmful changes. Right: Adaptive modification makes edits more controllable.}
    \label{fig:che:intro}
    \vspace{-0.5em}
\end{figure}

Harness Self-Evolution has emerged as a core focus in the field of Self-Evolving Agents. Current research on inference-time learning and adaptation extends well beyond the static distillation of context or the simple self-correction of outputs~\cite{khattab2023dspy, snell2024scaling}. Recent methodologies dynamically evolve external environments by directly rewriting agents' execution workflow and skill libraries through empirical feedback~\cite{lin2026agentic, zhang2026self}. This paradigm is particularly transformative in the domain of autonomous coding agents. In complex software engineering tasks, such as repository-level code generation and iterative debugging, agents autonomously optimize their tool chains, test-case generators, and code-retrieval structures~\cite{huang2026memoharness, lee2026metaharness}. As the harness becomes a holistically optimizable target, the editable surface expands substantially. However, this unbounded access introduces significant systemic vulnerabilities. Erroneous changes to core control flow or evaluation anchors during self-evolution can undermine system reliability. As shown in Figure~\ref{fig:che:intro}, the lack of scope control leads to blind trial-and-error and evolutionary drift, resulting in performance collapse~\cite{lin2606safety, xia2026rrsi}.

Therefore, dynamically determining which components are editable and which should remain frozen is essential during harness self-evolution. The appropriate modification scope depends on the capabilities of the model driving self-evolution~\cite{zhang2026self, xia2026rrsi}. Recent work distinguishes two self-evolution capabilities: harness-updating and harness-benefit~\cite{lin2026harness}. Modifying components beyond a model's capabilities may trigger evolutionary instability and catastrophic performance collapse~\cite{lin2026harness, lin2606safety}.

Consequently, during harness self-evolution, a broader modification scope does not necessarily translate to greater performance gains. To achieve robust self-evolution, an agent must dynamically align its modification scope with its intrinsic capabilities, thereby maximizing evolutionary gains while preventing systemic collapse.

To this end, we propose SEAMS (Self-Evolution with Adaptive Modification Scope). SEAMS explicitly maintains the current harness configuration alongside a cross-turn editable components set. We deconstruct evolvable components into a series of atomic modification units, each assigned an "editable" or "frozen" state to dictate its editability at any given evolutionary timestamp. During the evolution cycle, the framework tracks the modification scope targeted by candidate harnesses and determines whether to retain or roll back the edits based on validation assessments. Crucially, the framework dynamically calibrates its scope based on this evaluation feedback—shrinking the modification scope when performance regresses, and tentatively unfreezing eligible components when new repair needs arise. Experiments demonstrate that our scope-aware harness self-evolution system yields more stable evolutionary trajectories and a higher performance upper bound.

Our contributions are:
\begin{itemize}[leftmargin=*, labelindent=0pt]
    \item We propose SEAMS (Self-Evolution with Adaptive Modification Scope), which enables a more stable and reliable harness self-evolution process.

    \item We decompose the harness into atomic components, establish a modification scope through initial probe, and adapt this scope during evolution based on editing feedback and repair needs.

    \item Experiments across three backbones show that SEAMS outperforms all baselines under both matched iteration and matched token budgets with more stable evolution trajectories, generalizes to held-out Terminal-Bench and OOD SWE-bench Verified tasks without adaptation.
\end{itemize}

\section{Preliminary}
\label{sec:che:preliminary}

We study harness self-evolution, in which an agent system autonomously refines its harness through an iterative feedback loop to improve task performance. We organize this process around two roles: an executor that performs tasks by interacting with the task environment through the current harness, and an evolver that proposes harness modifications based on execution trajectories and evaluation feedback. Task outcomes are evaluated against predefined metrics and subsequently fed back to the evolver alongside the execution trajectories. In our experimental setting, the executor and evolver share one backbone model, whose parameters remain frozen throughout the evolution process.

Execution traces and task feedback provide evidence for harness improvement, but translating the evidence into effective modifications depends on both the model's ability to diagnose failures, devise repairs, and implement changes, and the modification scope. This space governs accessible components, viable repair strategies, and interaction complexity.

To facilitate an intuitive and controlled analysis of modification scope, we conduct our preliminary study on ALFWorld~\cite{ALFWorld20}, a text-based environment in which agents complete household tasks through textual commands. Similar to terminal-based coding tasks, ALFWorld requires agents to translate natural language instructions into sequences of executable commands and iteratively adjust their actions based on execution feedback.

\begin{figure}[t]
    \centering
    \vspace{-0.5em}
    \graphicspath{{figure/}}
    \includegraphics[width=\columnwidth]{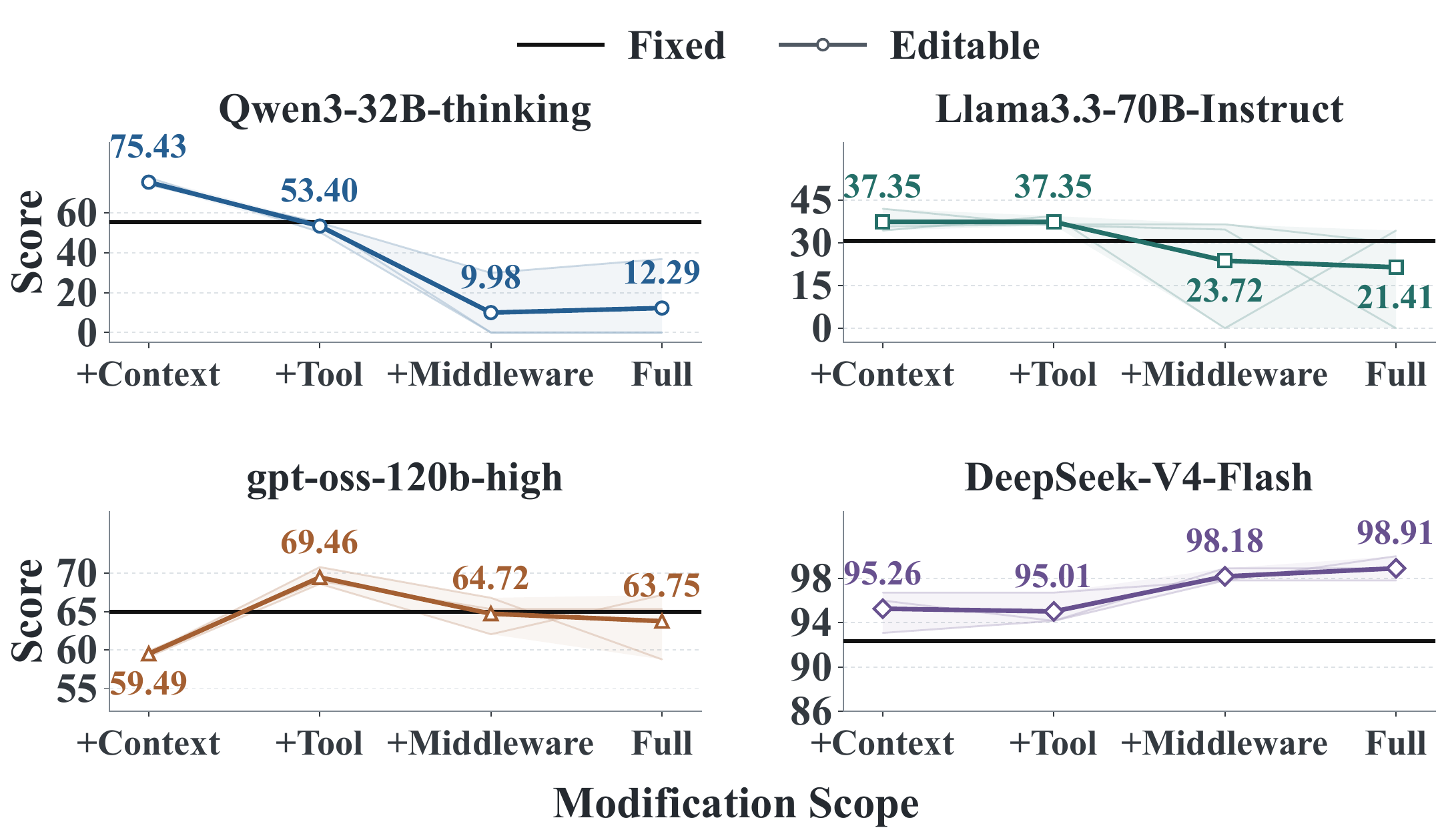}
    \caption{\textbf{Performance of Harness Self-Evolution under different modification scopes on ALFWorld.} The
    settings progressively expose context, tools, middleware,
    and the full editable workspace. Light lines represent individual trials, and shading indicates their value range.}
    \label{fig:che:scope-comparison}
    \vspace{-0.5em}
\end{figure}

\paragraph{Effect of Modification Scope Size in Self-Evolution.}
Representative approaches organize optimization around editable targets. ACE incrementally updates contextual strategies~\cite{zhang2026agentic}, whereas AHE allows broad exploration within a designated editable harness workspace~\cite{lin2026agentic}. 

We progressively grant modification access in an additive sequence: starting with context, expanding to include tools, then middlewares, and ultimately granting full mutability across all components.

As shown in Figure~\ref{fig:che:scope-comparison}, moving from context-only editing to full access reduces mean scores for Qwen3-32B~\cite{qwen3technicalreport} and Llama3.3-70B-Instruct~\cite{meta2024llama3}, whereas gpt-oss-120B~\cite{openai2025gptoss120bgptoss20bmodel} peaks at an intermediate scope and DeepSeek-V4-Flash~\cite{xu2026deepseek} performs best with full access. These observations reveal different responses to scope expansion across models, and that optimal modification scopes vary across models. An expansive scope allows for a broader modification space but places greater demands on the model's intrinsic capabilities. Conversely, a restricted scope, while narrowing the search space, risks precluding optimal structural adjustments otherwise executable by the model. This trade-off motivates our examination of the compatibility between model capabilities and the modification scope in harness self-evolution.

\paragraph{Effects of a Fixed Modification Scope Across Self-Evolution Stages.}

\begin{figure}[t]
    \centering
    \vspace{-0.5em}
    \graphicspath{{figure/}}
    \includegraphics[width=\columnwidth]{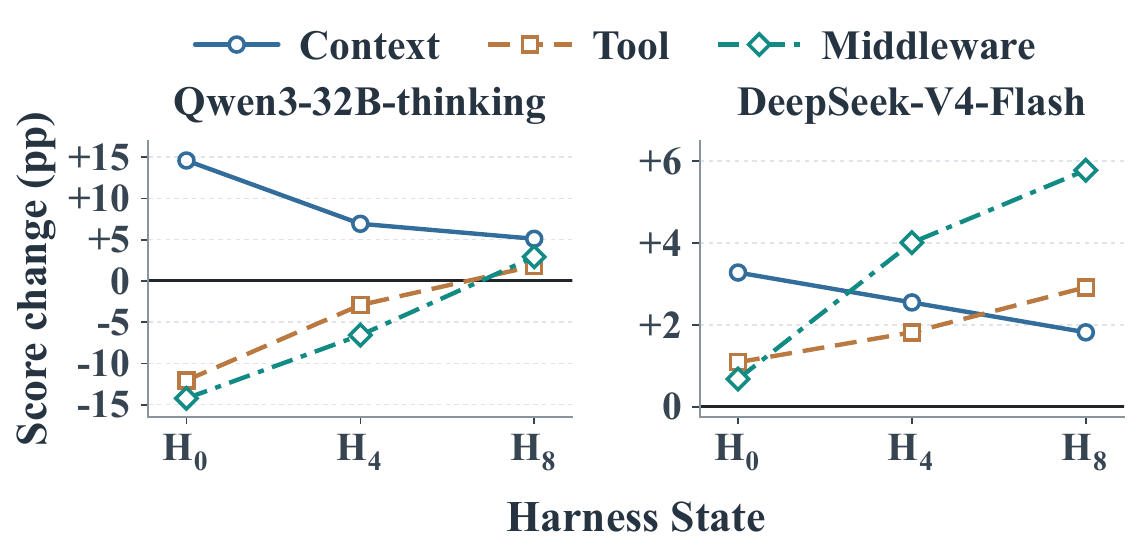}
    \caption{\textbf{Performance of fixed modification scope across different stages.} Within each model, the same component patch is independently applied to \(H_0\), \(H_4\), and \(H_8\). Gains are measured against the corresponding unmodified harness in percentage points (pp).}
    \label{fig:che:pre_gains}
    \vspace{-0.5em}
\end{figure}

\begin{figure}[t]
    \centering
    \vspace{-0.5em}
    \graphicspath{{figure/}}
    \includegraphics[width=\columnwidth]{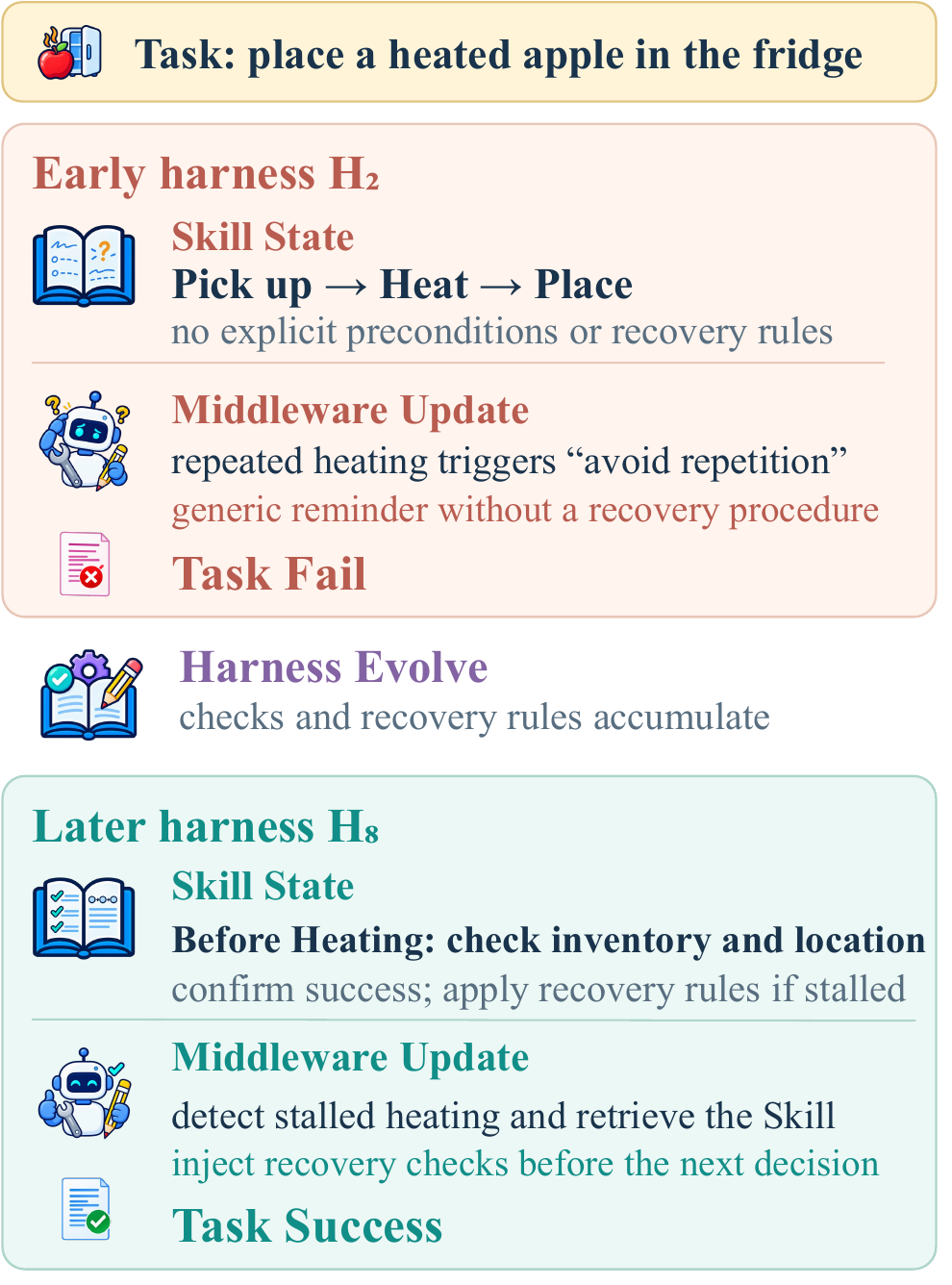}
    \caption{\textbf{Inter-component dependencies.} The Middleware remains fixed during Skill refinement and is updated later using the accumulated recovery rules to intervene when execution stalls.}
    \label{fig:che:pre_case}
    \vspace{-0.5em}
\end{figure}

To further investigate whether a static scope remains effective throughout the entire evolutionary trajectory, we apply a fixed modification scope across distinct stages of each model's evolution and evaluate the corresponding performance gains. As shown in Figure~\ref{fig:che:pre_gains}, tool and middleware edits transition from negative to positive gains for Qwen3. For DeepSeek, context edits exhibit diminishing returns, while middleware edits become more beneficial at later stages. These findings show that a modification's efficacy is highly dependent on the current harness state. Figure~\ref{fig:che:pre_case} illustrates this dependence through an observed interaction between Skill and Middleware. Initially, Skill provides only a coarse procedure, and generic middleware reminders lack concrete recovery guidance. As Skill accumulates explicit execution conditions and recovery rules, a later middleware edit injects the relevant rules when execution stalls, guiding corrective actions and improving task performance. Refining one component can thus create new repair opportunities elsewhere in the harness. A scope fixed at initialization may miss these opportunities.

\begin{figure*}[t]
    \centering
    \vspace{-0.5em}
    \includegraphics[width=\linewidth]{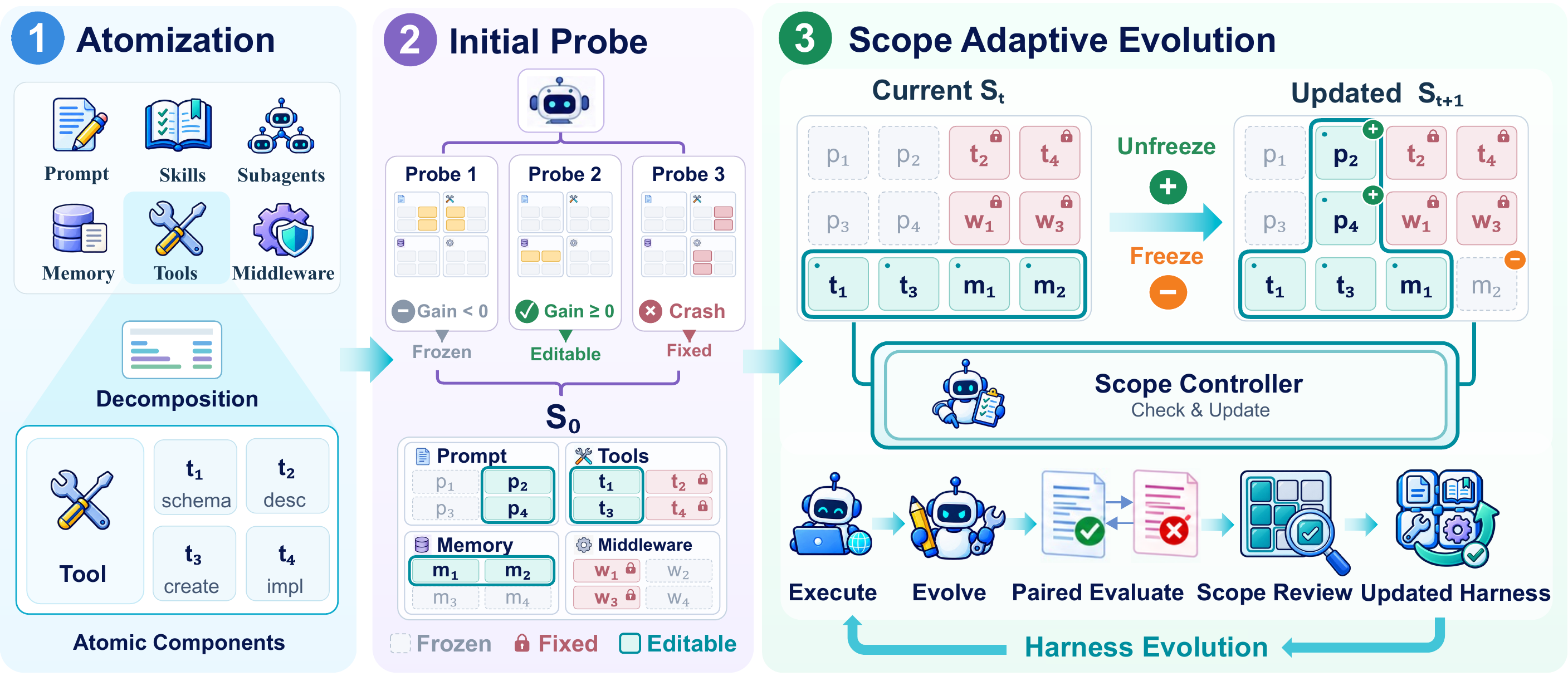}

    \caption{\textbf{Overview of SEAMS.} Atomic decomposition and initial probe establish the modification scope at the beginning. During evolution, the Scope Controller freezes or unfreezes atomic components. Frozen components may be reopened, whereas fixed components remain permanently excluded. \(p_i,t_i,m_i,w_i\) denote atomic components of prompts, tools, memory, and middleware, respectively, where \(i\) indexes components within each category.
    }
    \label{fig:method}
    \vspace{-0.5em}
\end{figure*}

\section{Method}
\label{sec:che:method}

In this section, we introduce SEAMS (Self-Evolution with Adaptive Modification Scope), which operates in three stages: decomposing the harness into atomic components, probing the initial modification scope, and performing scope-adaptive self-evolution.

\subsection{Components Atomization}
\label{sec:che:atoms}

An adaptive scope requires editable targets that can be located, checked, and associated with feedback across iterations. To avoid additional modification difficulty arising from component complexity, we decompose the harness into \emph{atomic components} based on behavioral responsibilities and runtime contracts. For example, a tool's schema, description, creation permission, and implementation are separate edit targets. Let \(\mathcal U\) denote the set of all atomic components; each atomic component has a persistent identity and a separately identifiable implementation region.

We also introduce an additional atomic component for each existing component that supports creating new components of the same type, enabling the agent to construct tools tailored to environmental requirements during self-evolution. More details are provided in Appendix~\ref{sec:che:appendix-atoms}.

\subsection{Initial Probe}
\label{sec:che:initial-boundary}

Task performance often varies with the model and the initial modification scope, as shown in Figure~\ref{fig:che:scope-comparison}. To select a suitable initial scope, we define three states for each component: \emph{editable} components permit modification, \emph{frozen} components are temporarily outside the scope, and \emph{fixed} components remain permanently excluded. SEAMS conducts multiple independent probes to determine which components should be editable and which should be frozen or fixed. Each probe examines a small subset of atomic components, and results are aggregated to broaden coverage until all components are covered or the probe budget is exhausted.

Each probe starts from the seed harness \(H_0\), executes realistic tasks, and uses execution traces and feedback to evolve. We then evaluate the modified harness on the same tasks to assess the efficacy of the candidate changes. A modified component qualifies for admission only if its corresponding probe passes performance checks, avoids execution crashes (details in Appendix~\ref{sec:che:appendix-preliminary-failures}), and yields a non-negative gain. We denote the set of all qualified components as the initial scope $S_0$. Formal evolution starts from the original \(H_0\) with \(S_0\). Additional probing rules are specified in Appendix~\ref{sec:che:appendix-probes}.

Moreover, to prevent probes from repeatedly focusing on the same few components, we limit the maximum number of probe modifications for each component. Once the limit is reached, the component is omitted from subsequent probe objects, directing exploration toward less-covered regions.

\subsection{Self-Evolution with Adaptive Scope}
\label{sec:che:boundary-adaptation}
\label{sec:che:boundary-controller}
\label{sec:che:cumulative-evolution}
\label{sec:che:evolve-agent}

As shown in Figures~\ref{fig:che:pre_gains} and~\ref{fig:che:pre_case}, patches on the same atomic component can yield different gains as the harness evolves, and the accumulated refinements can enable new interventions. We therefore adapt the modification scope using execution feedback and repair needs. The evolution loop processes candidates within the current scope, contracts the scope based on accumulated feedback, and expands it to support newly identified repairs.

\paragraph{Candidate processing.}
As shown in Figure~\ref{fig:method}, the Scope Controller identifies modified atomic components from each candidate's difference against the current harness and verifies that all changes fall within the current modification scope. We perform paired evaluation by running the current and candidate harnesses on the same task batch with the same model and evaluation settings. The paired gain is the mean per-task score difference, computed as the candidate score minus the current score. SEAMS retains candidates that satisfy scope and structural constraints and undergo valid evaluation, even when the paired gain is negative. Meanwhile, hard execution crashes trigger immediate rollback and freezing with cooldown. Evaluation and recovery rules are detailed in Appendix~\ref{sec:che:appendix-evaluation}.

\paragraph{Scope contraction.}
For each modified component, the controller maintains a window of recent distinct edits. Positive, zero, and negative paired gains contribute \(+1\), \(0\), and \(-1\), respectively; their sum defines the net feedback score of the candidates. Periodic checks freeze eligible atomic components when repeated negative outcomes and a sufficiently negative net score meet the freezing criteria. Frozen components enter cooldown and lose write access. This contraction restricts future modifications while preserving retained implementations, allowing harness implementations to accumulate independently of permission changes. Detailed feedback and freezing criteria are provided in Appendix~\ref{sec:che:appendix-feedback}.

\paragraph{Scope expansion.}
After candidate processing and any scheduled freezing, the read-only Scope Reviewer uses the evolution report, controller-confirmed outcome, and component inventory supplied in its prompt to propose repairs requiring access beyond the current scope. Together with contraction, these transitions determine \(S_{t+1}\), the next iteration's modification scope. Detailed unfreezing criteria are provided in Appendix~\ref{sec:che:appendix-feedback}.

\definecolor{cheExpOursBg}{HTML}{EAF3FF}
\definecolor{cheExpRqAccent}{HTML}{23496B}
\definecolor{cheExpRqTagBg}{HTML}{DCEAF7}
\definecolor{cheExpRqRule}{HTML}{B2C7D9}

\section{Experiments}
\label{sec:che:experiments}

Our experiments are around 4 research questions:

\par\smallskip
\begingroup
\noindent\begin{minipage}{\linewidth}
\small
\newcommand{\cheExpRqTag}[1]{%
    \begingroup
    \setlength{\fboxsep}{2pt}%
    \colorbox{cheExpRqTagBg}{%
        \makebox[\dimexpr2.5em-2\fboxsep\relax][c]{%
            \textcolor{cheExpRqAccent}{\sffamily\bfseries\strut #1}}}%
    \endgroup
}
\newcommand{\cheExpRqTitle}[1]{%
    \textcolor{cheExpRqAccent}{\normalsize\bfseries #1}%
}
\setlength{\tabcolsep}{0pt}
\renewcommand{\arraystretch}{1.08}
\setlength{\aboverulesep}{4pt}
\setlength{\belowrulesep}{4pt}
\arrayrulecolor{cheExpRqRule}
\begin{tabularx}{\linewidth}{@{}p{2.5em}@{\hspace{0.65em}}>{\raggedright\arraybackslash}X@{}}
\toprule[0.8pt]
    \cheExpRqTag{RQ1} & \cheExpRqTitle{Effectiveness}\newline
    Is our method effective, stable, and generalizable? \\
\midrule[0.25pt]
    \cheExpRqTag{RQ2} & \cheExpRqTitle{Attribution}\newline
    How much does each design choice contribute? \\
\midrule[0.25pt]
    \cheExpRqTag{RQ3} & \cheExpRqTitle{Efficiency}\newline
    How efficient is SEAMS? \\
\midrule[0.25pt]
    \cheExpRqTag{RQ4} & \cheExpRqTitle{Scope Dynamics}\newline
    How does the modification scope evolve? \\
\bottomrule[0.8pt]
\end{tabularx}
\end{minipage}
\par\endgroup
\arrayrulecolor{black}
\smallskip

\subsection{Settings}
\label{sec:che:experiment-setup}

\paragraph{Benchmarks \& Models.}
We evolve the harness on Terminal-Bench 2.1~\cite{merrill2026terminal} and evaluate out-of-distribution (OOD) generalization on SWE-bench Verified~\cite{jimenez2024swe}. All evolution methods start from the same NexAU-based~\cite{nexagi2025nexau, teamNexN1AgenticModels2025} seed harness. We run harness on DeepSeek-V4-Flash-0731~\cite{xu2026deepseek}, Muse-Glimmer-30B-high-reasoning~\cite{meta2026museglimmer}, and Qwen3.5-35B-A3B-thinking~\cite{qwen3.5}. The same model serves as the executor, evolver, and reviewer. Model parameters remain fixed, and reasoning settings are held constant across methods.

\paragraph{Baselines \& Budget.}
We compare SEAMS against the un-evolved \emph{Seed Harness}, ACE~\cite{zhang2026agentic}, and AHE~\cite{lin2026agentic} under the same backbone, seed harness, and tasks, as well as two human-designed harnesses, Codex CLI~\cite{openai2025codexcli} and OpenCode CLI~\cite{anomaly2025opencode} (Appendix~\ref{sec:che:appendix-human-harnesses}). AHE and SEAMS run for at most 60 evolution iterations; ACE runs for at most 60 build iterations, stopping early if its playbook reaches its official capacity limit (Appendix~\ref{sec:che:appendix-experiments}).

\paragraph{Evaluation protocol.}
We report the Pass@1 score over tasks. In the main comparison (Table~\ref{tab:main-results}), evolution and checkpoint selection use all 89 Terminal-Bench 2.1 tasks: for AHE and SEAMS, we evaluate one harness per 10-iteration block on all 89 tasks (Appendix~\ref{sec:che:appendix-fulleval}) and report the selected checkpoint's mean Pass@1 over three full runs, then evaluate it on SWE-bench Verified without adaptation. To separate optimization from generalization and test robustness, we further evaluate a held-out Terminal-Bench split, three-seed independent runs, a matched 1.5B-token budget, and an alternative seed harness (\texttt{mini-swe-agent}) with full tables provided in Appendices~\ref{sec:che:appendix-heldout}--\ref{sec:che:appendix-miniswe}.

\subsection{Main Results (RQ1)}
\label{sec:che:main-results}

\paragraph{Overall performance.}
As shown in Table~\ref{tab:main-results}, SEAMS achieves the highest Terminal-Bench 2.1 Pass@1 score across all three backbone models, exceeding the strongest evaluated baseline for each model by 3.37--4.49 percentage points. Across the three backbone models, the SEAMS-evolved harness also outperforms both Codex and OpenCode, improving Pass@1 by 5.61--6.74 percentage points over the stronger human-designed baseline.

\begin{table*}[t]
\centering
\small
\setlength{\tabcolsep}{2.5pt}
\renewcommand{\arraystretch}{1.2}
\begin{tabularx}{\textwidth}{@{}l*{3}{
    >{\hsize=0.8\hsize\linewidth=\hsize\centering\arraybackslash}X
    >{\hsize=1.1\hsize\linewidth=\hsize\centering\arraybackslash}X
    >{\hsize=1.1\hsize\linewidth=\hsize\centering\arraybackslash}X
}@{}}
\toprule
& \multicolumn{3}{c}{\shortstack{\textbf{Qwen3.5-35B-A3B-thinking}}}
& \multicolumn{3}{c}{\shortstack{\textbf{Muse-Glimmer-30B-high}}}
& \multicolumn{3}{c}{\shortstack{\textbf{DeepSeek-V4-Flash-0731}}} \\
\cmidrule(lr){2-4}\cmidrule(lr){5-7}\cmidrule(l){8-10}
\textbf{Method}
& \mbox{\textbf{Pass@1}\,$\uparrow$} & \mbox{\textbf{Evo-Tok.}\,$\downarrow$} & \mbox{\textbf{Exe-Tok.}\,$\downarrow$}
& \mbox{\textbf{Pass@1}\,$\uparrow$} & \mbox{\textbf{Evo-Tok.}\,$\downarrow$} & \mbox{\textbf{Exe-Tok.}\,$\downarrow$}
& \mbox{\textbf{Pass@1}\,$\uparrow$} & \mbox{\textbf{Evo-Tok.}\,$\downarrow$} & \mbox{\textbf{Exe-Tok.}\,$\downarrow$} \\
\midrule
\textbf{OpenCode}
& 26.97 & \textemdash & 3.32 & 41.57 & \textemdash & \textbf{1.80} & 51.69 & \textemdash & 1.59 \\
\textbf{Codex}
& 22.47 & \textemdash & 4.54 & 40.45 & \textemdash & 4.75 & 62.92 & \textemdash & 2.08 \\
\midrule
\textbf{Seed Harness}
& 24.72 & \textemdash & 1.39 & 35.96 & \textemdash & 2.63 & 58.43 & \textemdash & 1.94 \\
\textbf{ACE}
& 28.09 & 94.27 & 1.67 & 39.33 & 124.83 & 3.02 & 65.17 & 83.85 & 1.99 \\
\textbf{AHE}
& 26.97 & \textbf{69.13} & 1.42 & 43.82 & \textbf{79.93} & 2.63 & 66.29 & \textbf{54.74} & 2.31 \\
\midrule
\rlap{\textcolor{cheExpOursBg}{%
    \rule[-\dp\csname @arstrutbox\endcsname]{\textwidth}{%
        \dimexpr\ht\csname @arstrutbox\endcsname+\dp\csname @arstrutbox\endcsname\relax}%
}}\textbf{Ours}
& \textbf{32.58} & 73.87 & \textbf{1.28} & \textbf{47.19} & 88.81 & 2.99 & \textbf{69.66} & 61.64 & \textbf{1.51} \\
\bottomrule
\end{tabularx}
\caption{The Pass@1 score (\%) and token consumption on Terminal-Bench 2.1 across three backbone models. Evo-Tok. denotes mean token consumption per evolution iteration; Exe-Tok. denotes mean execution tokens per task during evaluation. Both token metrics are reported in millions. Bold marks the best reported value in each column.}
\label{tab:main-results}
\end{table*}

\begin{figure*}[t]
    \centering
    \vspace{-0.5em}
    \graphicspath{{figure/}}
    \includegraphics[width=0.95\textwidth]{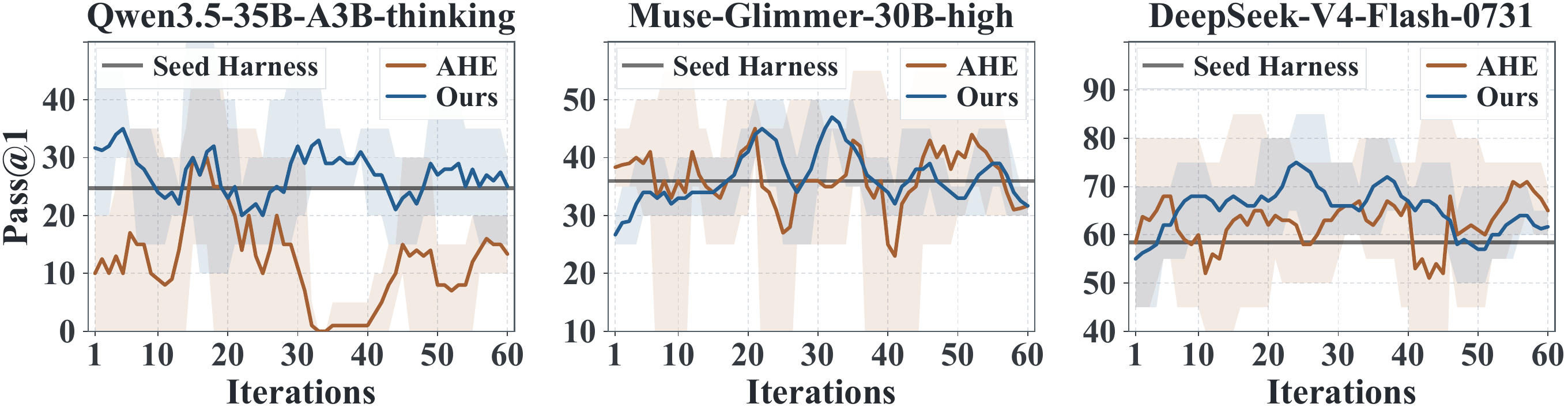}
    \caption{\textbf{Evolution trajectories.} The Pass@1 scores on Terminal-Bench 2.1 for Qwen3.5 (left), Muse (middle), and DeepSeek (right). Blue and orange curves denote SEAMS and AHE, respectively; black horizontal lines mark seed-harness scores. Curves show five-iteration moving averages of Pass@1 on 20-task evolution batches, with shaded bands indicating the corresponding minimum--maximum ranges.}
    \label{fig:che:training_curves}
    \label{fig:che:training-curves-muse}
    \vspace{-0.5em}
\end{figure*}

\paragraph{Evolution stability.}
As shown in Figure~\ref{fig:che:training_curves}, Harnesses evolved with SEAMS generally maintain more stable performance than their AHE counterparts. Across three backbones, we observed no execution crashes in SEAMS iterations, while AHE recorded crashes in 27 of 180 iterations. Moreover, SEAMS achieved higher mean Pass@1 across all three backbones  and fell below the seed harness at only 1 of 18 full-benchmark checkpoints, compared with 5 of 18 for AHE. More details are provided in Appendix~\ref{sec:che:appendix-trajdetail}.

% With Qwen3.5, the SEAMS-evolved harness maintains higher scores over most iterations, whereas the AHE-evolved harness undergoes prolonged near-zero performance and recovers only partially. With DeepSeek, the SEAMS-evolved harness achieves higher scores during much of the early and middle stages of evolution. With Muse, it avoids the sharp score drops observed under AHE around iterations 25 and 40, maintaining steadier performance through these periods. These trajectories support more within-run stable harness self-evolution with SEAMS across different backbone models. More details about across-run variability and periodic full-benchmark evaluations are provided in Appendices~\ref{sec:che:appendix-multi-seed} and \ref{sec:che:appendix-trajdetail}.

\begin{figure*}[t]
    \centering
    \vspace{-0.8em}
    \graphicspath{{figure/}}
    \includegraphics[width=\textwidth]{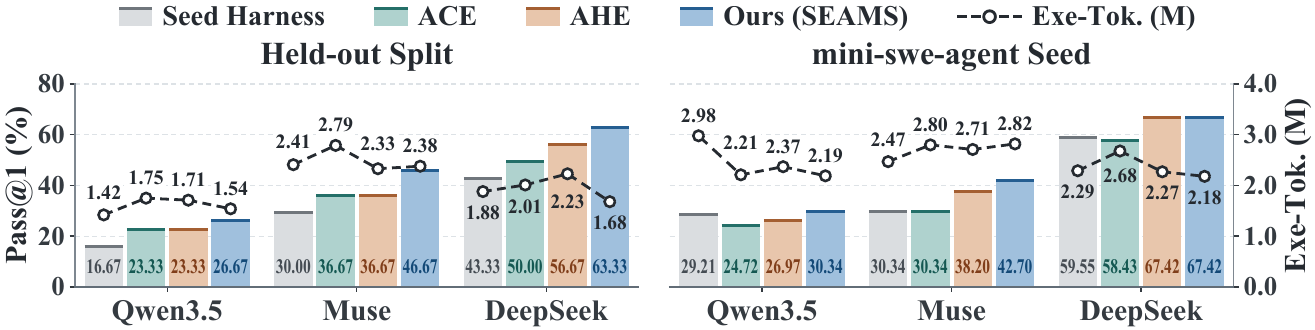}
    \caption{\textbf{Generalization on Terminal-Bench 2.1.} Held-out 30-task split (left) and \texttt{mini-swe-agent} seed (right). Bars show Pass@1 (\% $\uparrow$, left axis); dashed lines show mean execution tokens per task (Exe-Tok., M $\downarrow$, right axis).}
    \label{fig:che:generalization}
    \vspace{-1.1em}
\end{figure*}

\paragraph{Generalization.}
We evaluate generalization along three dimensions. \emph{(i) Within-benchmark generalization.} As shown in the left panel of Figure~\ref{fig:che:generalization}, we evaluate SEAMS on 30 held-out Terminal-Bench 2.1 tasks. SEAMS outperforms the strongest baseline by
3.33 pp on Qwen3.5, 10.00 pp on Muse, and 6.67 pp on DeepSeek, while consuming the fewest execution tokens among evolved methods on Qwen3.5 and DeepSeek. \emph{(ii) Out-of-distribution (OOD) generalization.} We report the transfer results on SWE-bench Verified without further adaptation in Table~\ref{tab:swebench-verified}. SEAMS achieves the highest score across all three models. We also provide paired comparisons with 95\% confidence intervals in Appendix~\ref{sec:che:appendix-swebench-paired}. \emph{(iii) Generalization across seed harnesses.} We report results using \texttt{mini-swe-agent} as the shared seed harness in the right panel of Figure~\ref{fig:che:generalization}. SEAMS achieves the highest Pass@1 on Qwen3.5 (30.34\%) and Muse (42.70\%) and ties AHE for the highest Pass@1 on DeepSeek (67.42\%). Detailed results are provided in Appendices~\ref{sec:che:appendix-heldout} and~\ref{sec:che:appendix-miniswe}.

\subsection{Analysis}
\label{sec:che:experiment-analysis}

In this section, we conduct ablation studies and analyze token efficiency and modification scope dynamics.
For brevity, we use DeepSeek, Muse, and Qwen3.5 to denote the corresponding model configurations in Table~\ref{tab:main-results}.

\subsubsection{Ablation Studies (RQ2)}
\label{sec:che:ablations}

We ablate each design choice on Qwen3.5 and DeepSeek while keeping all other settings fixed (Table~\ref{tab:che:ablations}). Every variant degrades Pass@1 on both models, with model-dependent magnitudes.

\paragraph{Atomic decomposition \& initial probe.}
Using the original coarse-grained components as modification units reduces Pass@1 by 10.11 pp on Qwen3.5 and 1.12 pp on DeepSeek. Replacing the initial probe with random scope initialization leads to drops of 4.49 pp and 1.12 pp, respectively. The performance decline in both models indicates the value of atomic decomposition and initial probe.

\paragraph{Adaptive scope \& feedback-driven policy.}
Keeping the scope fixed at \(S_0\) reduces Pass@1 by 2.24 pp on Qwen3.5 and 5.62 pp on DeepSeek. Making all eligible components editable throughout evolution (\emph{All-Scope}) leads to drops of 13.48 pp and 2.24 pp, respectively. Allowing only scope expansion (\emph{Expansion-Only}) resulted in a performance decline across both backbones. Replacing feedback-driven scope updates with budget-matched random freezing and unfreezing reduces Pass@1 by 10.11 pp and 5.62 pp, respectively.

\paragraph{Rollback on negative paired gain.}
Both SEAMS and this ablation roll back hard execution crashes, but SEAMS retains valid, runnable edits even with negative paired gain and updates future permissions instead. Immediately reverting any negative-gain candidate (\emph{Rollback on negative paired gain}) reduces Pass@1 by 3.37 pp on both models, supporting the separation of implementation retention from permission updates so intermediate edits can be refined.

We provide additional sensitivity analyses of the initial probe size and freezing threshold in Appendix~\ref{sec:che:appendix-sensitivity}.

\begin{table}[t]
\centering
\small
\setlength{\tabcolsep}{3pt}
\renewcommand{\arraystretch}{1.08}
\resizebox{\columnwidth}{!}{%
\begin{tabular}{@{}lrrrrrr@{}}
\toprule
& \multicolumn{2}{c}{\textbf{Qwen3.5}}
& \multicolumn{2}{c}{\textbf{Muse}}
& \multicolumn{2}{c}{\textbf{DeepSeek}} \\
\cmidrule(lr){2-3}
\cmidrule(lr){4-5}
\cmidrule(l){6-7}
\textbf{Method}
& \textbf{Score $\uparrow$} & \textbf{Tok. $\downarrow$}
& \textbf{Score $\uparrow$} & \textbf{Tok. $\downarrow$}
& \textbf{Score $\uparrow$} & \textbf{Tok. $\downarrow$} \\
\midrule
Seed Harness
& 59.4 & 1.48 & 44.6 & \textbf{5.06} & 88.2 & 1.06 \\
ACE
& 51.6 & \textbf{1.46} & 46.2 & 5.94 & 79.8 & 2.19 \\
AHE
& 57.6 & 1.68 & 47.2 & 5.15 & 80.4 & 1.42 \\
\rowcolor{cheExpOursBg}
\textbf{Ours}
& \textbf{60.0} & \textbf{1.46} & \textbf{48.4} & 5.57 & \textbf{88.6} & \textbf{0.94} \\
\bottomrule
\end{tabular}%
}
\caption{OOD evaluation on SWE-bench Verified. Qwen3.5, Muse, and DeepSeek are shorthand for the corresponding model configurations in Table~\ref{tab:main-results}.
Evolved methods use their best harness selected on Terminal-Bench 2.1; Seed Harness is evaluated without evolution.
Score is the resolution rate (\%);
Tok. denotes mean execution tokens per task during
evaluation (millions).}
\label{tab:swebench-verified}
\end{table}

\begin{table}[t]
\centering
\small
\setlength{\tabcolsep}{6pt}
\renewcommand{\arraystretch}{1.08}
\begin{tabular}{@{}lrr@{}}
\toprule
\textbf{Variant}
& \shortstack{\textbf{Qwen3.5}\\\textbf{Pass@1 $\uparrow$}}
& \shortstack{\textbf{DeepSeek}\\\textbf{Pass@1 $\uparrow$}} \\
\midrule
\rowcolor{cheExpOursBg}\textbf{Ours} & \textbf{32.58} & \textbf{69.66} \\
w/o Atomic Decomposition & 22.47 & 68.54 \\
w/o Initial Probe & 28.09 & 68.54 \\
w/o Adaptive Scope & 30.34 & 64.04 \\
\midrule
All-Scope & 19.10 & 67.42 \\
Expansion-Only & 28.09 & 66.29 \\
Random Freezing \& Unfreezing & 22.47 & 64.04 \\
Rollback on Negative Paired Gain & 29.21 & 66.29 \\
\bottomrule
\end{tabular}
\caption{Ablation results on Terminal-Bench 2.1. Model configurations follow Table~\ref{tab:main-results}.}
\label{tab:che:ablations}
\end{table}

\subsubsection{Cost and Efficiency (RQ3)}
\label{sec:che:experiment-cost}

\paragraph{Task-execution cost.}
As shown in Tables~\ref{tab:main-results} and~\ref{tab:swebench-verified}, SEAMS achieves the highest Pass@1 score and the lowest mean execution token consumption on both benchmarks with DeepSeek and Qwen3.5 as the backbone models. On Terminal-Bench 2.1, SEAMS is more token-efficient than Codex across all three models and OpenCode on DeepSeek and Qwen3.5. On Muse, SEAMS achieves the highest Pass@1 while using more tokens than Seed, AHE, and OpenCode, but fewer than ACE and Codex.

\paragraph{Evolution cost and matched-budget comparison.}
SEAMS uses fewer tokens per iteration than ACE on all models, and 6.9--12.6\% more than AHE (Table~\ref{tab:main-results}). Per-iteration breakdown in Appendix~\ref{sec:che:appendix-token-breakdown} shows that execution and paired evaluation dominate (64.36--75.30\%) and candidate generation takes 18.01--20.91\%, whereas scope review adds only 0.17--0.48\% and amortized initial probing accounts for 6.52--14.25\%. Under a strictly matched 1.5B-token total optimization budget, SEAMS still leads across all three backbones. More details are provided in Appendix~\ref{sec:che:appendix-matched-budget}.

\subsubsection{Scope Dynamics (RQ4)}
\label{sec:che:experiment-boundary}

\begin{figure}[t]
    \centering
    \vspace{-0.5em}
    \graphicspath{{analysis/figures/}{figures/}{figure/}}
    \includegraphics[width=0.94\columnwidth]{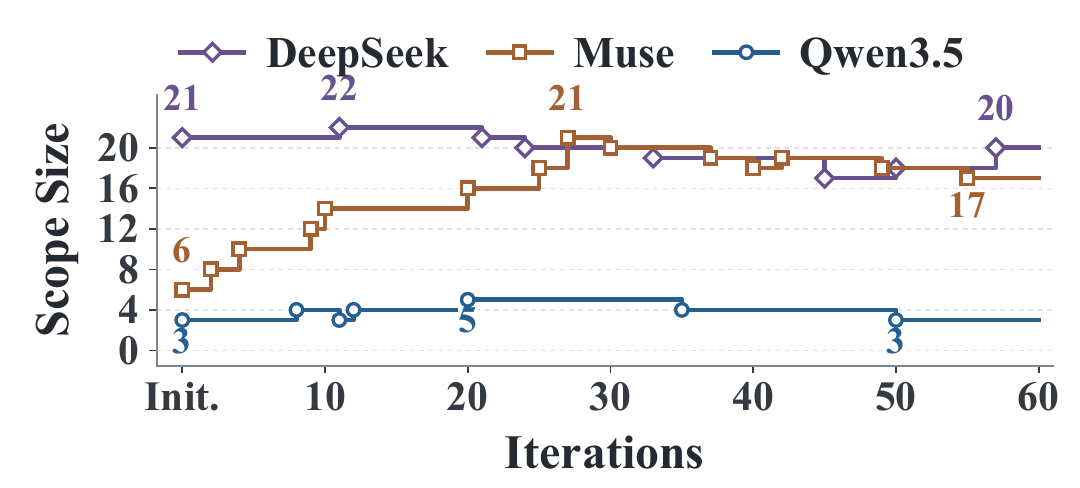}
    \caption{\textbf{Scope dynamics.} Number of editable atomic components over 60 evolution iterations. Init. denotes the initial scope; markers indicate the initial state and subsequent scope changes.}
    \label{fig:che:boundary-dynamics}
    \vspace{-0.5em}
\end{figure}

We track the editable scope size \(|S_t|\) over 60 iterations. As shown in Figure~\ref{fig:che:boundary-dynamics}, Qwen3.5 maintains a narrow scope of 3--5 components. DeepSeek begins with a broad scope, progressively freezes components, and later unfreezes components gradually. Muse increases its scope from 6 to 21 components before reducing it to 17. Across all runs, scope expansion both unlocks initially excluded components and readmits frozen components (5 of 13 freezes readmitted and edited). These trajectories show distinct patterns of permission allocation across models and suggest potential benefits from dynamically adjusting the modification scope in response to repair needs and execution feedback. Moreover, multi-component patches are rare (6.98\% on DeepSeek, 3.77\% on Muse, 0\% on Qwen3.5), mitigating attribution ambiguity. Full permission timelines and more details appear in Appendices~\ref{sec:che:appendix-boundary-dy} and \ref{sec:che:appendix-readmission}.

\section{Related Work}
\label{sec:che:related-work}

\paragraph{Agent Harness.}
Harness engineering treats the infrastructure surrounding a model---including its instructions, tools and interfaces, memory, execution constraints, and feedback mechanisms---as an integral part of agent design~\cite{rajasekaran2026harnessdesign,lopopolo2026harness,trivedy2026harness,anthropic2025claudecode,openai2025codexcli,anomaly2025opencode}. This infrastructure connects model reasoning to environmental interaction: tool-augmented methods interleave reasoning, actions, and observations~\cite{yao2022react}, where coding agents support these interactions through interfaces for repository navigation, file editing, and command execution~\cite{yang2024swe,wang2025openhands}. Scaffold taxonomies and empirical studies characterize how such mechanisms are organized within broader agent architectures~\cite{rombaut2026scaffold,xia2025demystifying}. Component-based frameworks make these designs composable: AgentScope abstracts messages, model interfaces, memory, and tools into foundational components with unified interfaces for agent construction~\cite{gao2025agentscope}. We further decompose the harness into \emph{atomic components} to enable finer-grained edits and permission control during self-evolution.

\paragraph{Agent Self-Evolution.}
Agent self-evolution uses experience and feedback to improve subsequent behavior. At the level of behavioral guidance, methods use self-critique and reflection~\cite{madaan2023selfrefine,shinn2023reflexion}, distill reusable knowledge across tasks~\cite{zhao2024expel}, and optimize prompts and instructions~\cite{khattab2023dspy,zhang2026agentic,agrawal2026gepareflectivepromptevolution,opsahlong2024optimizing}. Optimization also extends to executable skills, workflows, and agent programs~\cite{wang2023voyager,xia2026skillrl,novikov2025alphaevolve,hu2025adas,zhang2025aflow,zhou2024symbolic,zhang2025darwin}, and ultimately to the broader harness that governs execution~\cite{lou2026autoharness,lin2026agentic,lee2026metaharness}. As modifications span more components, controlling their effects becomes central to reliable evolution. Existing approaches regulate candidate generation and validation through regression screening~\cite{zhang2026self}, separate optimization of structural and guidance components~\cite{zhang2026harnesscompass}, explicit editable and forbidden targets~\cite{chen2026failed}, or annealed edit budgets~\cite{xia2026rrsi}. Studies of forgetting and failure amplification further motivate controls on continued updates~\cite{kang2026harness,lin2606safety}. SEAMS instead treats the modification scope itself as an evolving variable, dynamically freezing or unfreezing individual components based on editing feedback and emerging repair needs.

\section{Conclusion}
\label{sec:che:conclusion}

We propose SEAMS, a framework that jointly adapts harness implementations and modification scopes. Across three backbone models and two seed harnesses, SEAMS improves Terminal-Bench 2.1 performance and evolution stability under both matched iteration and matched token budgets, generalizes to held-out Terminal-Bench tasks, and transfers to SWE-bench Verified without adaptation. Ablations, random-scope baselines, and scope dynamics highlight modification scope as a key design variable for reliable harness self-evolution.

\section*{Limitations}
\label{section:limitation}

Our study has three limitations that motivate further investigation:

\begin{itemize}[leftmargin=*, labelindent=0pt]

    \item \textbf{Evaluation Scope.}
    Our main experiments cover three backbone models and two benchmarks, with evolution methods sharing a NexAU-based seed harness. Evaluation across additional task domains and seed architectures would further characterize the method's applicability.

    \item \textbf{Evolution Overhead.}
    SEAMS incurs upfront evaluation costs during the initial probe stage and per-iteration costs for scope review. Budget-aware probe allocation and review scheduling are potential directions for reducing this overhead.

    \item \textbf{Feedback Granularity.}
    Scope updates use paired outcomes of joint component edits on task batches. This feedback supports decisions about the edited set but does not separately estimate each component's contribution. Finer-grained credit assignment may improve scope selection when component interactions affect editing outcomes.

\end{itemize}

\bibliography{reference}

\clearpage
\appendix

\definecolor{chePrelimGroupBg}{HTML}{EAF3FF}
\definecolor{chePrelimPositive}{HTML}{238B57}
\definecolor{chePrelimNegative}{HTML}{C43C39}
\providecommand{\chePrelimStat}[2]{\ensuremath{#1\,{\scriptstyle\pm\,#2}}}
\providecommand{\chePrelimPos}[1]{\textcolor{chePrelimPositive}{\ensuremath{+#1}}}
\providecommand{\chePrelimNeg}[1]{\textcolor{chePrelimNegative}{\ensuremath{-#1}}}
\section{Preliminary Experimental Details}
\label{sec:che:appendix-preliminary}

This appendix provides the setup and results for the modification-scope comparison, edit-induced execution failures, and fixed-patch replay in our preliminary study. The two quantitative experiments examine how editing outcomes vary across models and how the gain from a fixed patch changes with the harness state.

\subsection{Modification-Scope Comparison}
\label{sec:che:appendix-preliminary-scope}

\paragraph{Settings.}
We evaluate Qwen3-32B, Llama3.3-70B-Instruct, DeepSeek-V4-Flash, and gpt-oss-120B on ALFWorld. For each model, the executor and evolver use the same model with fixed parameters. Under each modification scope, we conduct three independent single-step optimization trials using execution traces from the seed harness, then reevaluate each candidate on the tasks that provided its feedback. Every trial starts from the seed harness rather than a previously modified candidate. \emph{Standard} denotes the unmodified seed, whose recorded score serves as the shared baseline for all three trials.

\paragraph{Modification scopes.}
The four settings define nested modification scopes: \emph{Context} permits edits to contextual instructions and strategies; \emph{+Tool} additionally permits tool-related edits; \emph{+Middleware} adds middleware; and \emph{Full} includes all remaining eligible harness regions. Each setting contains the preceding scope. These settings specify editing permissions, not separate optimization methods; Context therefore does not represent the complete ACE method. In all settings, model parameters, the task environment, and evaluation infrastructure remain fixed.

\paragraph{Metrics and aggregation.}
Let \(s_{m,b}^{(r)}\in[0,1]\) be the recorded task success rate for model \(m\), scope \(b\), and trial \(r\). We report percentage scores \(S_{m,b}^{(r)}=100s_{m,b}^{(r)}\). With \(R=3\), the mean and sample standard deviation are
\begin{equation}
\label{eq:che:preliminary-aggregation}
\begin{aligned}
\overline S_{m,b}
&=\frac{1}{R}\sum_{r=1}^{R}S_{m,b}^{(r)},\\
\operatorname{SD}_{m,b}
&=\sqrt{\frac{\sum_{r=1}^{R}(S_{m,b}^{(r)}-\overline S_{m,b})^2}{R-1}}.
\end{aligned}
\end{equation}
As shown in Figure~\ref{fig:che:scope-comparison}, the shaded bands span the observed minimum and maximum across trials; they do not represent standard deviations or confidence intervals. We retain all recorded zero scores, which may reflect either unsuccessful task execution or an execution crash. Because candidates are reevaluated on the feedback tasks, this comparison measures adaptation to those tasks rather than generalization to unseen tasks.

\begin{table*}[t]
\centering
\small
\setlength{\tabcolsep}{5pt}
\renewcommand{\arraystretch}{1.14}
\begin{tabularx}{\textwidth}{@{}l*{5}{>{\centering\arraybackslash}X}@{}}
\toprule
\textbf{Model} & \textbf{Standard} & \textbf{Context}
& \textbf{+Tool} & \textbf{+Middleware} & \textbf{Full} \\
\midrule
Qwen3-32B & 55.47
& \chePrelimStat{\mathbf{75.43}}{2.01}
& \chePrelimStat{53.40}{2.64}
& \chePrelimStat{9.98}{17.28}
& \chePrelimStat{12.29}{21.28} \\
Llama3.3-70B-Instruct & 30.66
& \chePrelimStat{\mathbf{37.35}}{4.07}
& \chePrelimStat{\mathbf{37.35}}{1.80}
& \chePrelimStat{23.72}{20.57}
& \chePrelimStat{21.41}{18.67} \\
DeepSeek-V4-Flash & 92.34
& \chePrelimStat{95.26}{1.93}
& \chePrelimStat{95.01}{1.47}
& \chePrelimStat{98.18}{0.64}
& \chePrelimStat{\mathbf{98.91}}{1.10} \\
gpt-oss-120B & 64.96
& \chePrelimStat{59.49}{0.37}
& \chePrelimStat{\mathbf{69.46}}{1.17}
& \chePrelimStat{64.72}{2.43}
& \chePrelimStat{63.75}{4.41} \\
\bottomrule
\end{tabularx}
\caption{ALFWorld success rates (\%) under nested editable scopes. Candidate results are mean $\pm$ sample SD across three single-step optimization trials. Standard reports the seed-harness score. Bold marks the highest candidate mean for each model, including ties.}
\label{tab:che:preliminary-scope-summary}
\end{table*}

\begin{table}[t]
\centering
\small
\setlength{\tabcolsep}{3pt}
\renewcommand{\arraystretch}{1.08}
\begin{tabularx}{\columnwidth}{@{}*{4}{>{\centering\arraybackslash}X}@{}}
\toprule
\textbf{Context}
& \textbf{+Tool} & \textbf{+Middleware} & \textbf{Full} \\
\midrule
\rowcolor{chePrelimGroupBg}
\multicolumn{4}{c}{\textbf{Qwen3-32B}} \\
74.45 & 54.74 & 0.00 & 0.00 \\
74.09 & 55.11 & 29.93 & 36.86 \\
77.74 & 50.36 & 0.00 & 0.00 \\
\midrule
\rowcolor{chePrelimGroupBg}
\multicolumn{4}{c}{\textbf{Llama3.3-70B-Instruct}} \\
35.77 & 36.50 & 36.50 & 29.93 \\
34.31 & 39.42 & 0.00 & 34.31 \\
41.97 & 36.13 & 34.67 & 0.00 \\
\midrule
\rowcolor{chePrelimGroupBg}
\multicolumn{4}{c}{\textbf{DeepSeek-V4-Flash}} \\
96.71 & 96.71 & 97.81 & 100.00 \\
95.99 & 94.16 & 97.81 & 97.81 \\
93.07 & 94.16 & 98.91 & 98.91 \\
\midrule
\rowcolor{chePrelimGroupBg}
\multicolumn{4}{c}{\textbf{gpt-oss-120B}} \\
59.12 & 68.61 & 62.04 & 67.15 \\
59.49 & 70.80 & 66.79 & 58.76 \\
59.85 & 68.98 & 65.33 & 65.33 \\
\bottomrule
\end{tabularx}
\caption{ALFWorld success rates (\%) from three independent samples per model and editable scope. Each column within a model group lists the three single-step optimization results underlying Table~\ref{tab:che:preliminary-scope-summary}. Zeros are observed outcomes, not missing values.}
\label{tab:che:preliminary-scope-trials}
\end{table}

\paragraph{Observed pattern.}
As shown in Tables~\ref{tab:che:preliminary-scope-summary} and~\ref{tab:che:preliminary-scope-trials}, harnesses optimized with Qwen3 attain their highest mean success rate under Context, while those optimized with Llama tie under Context and +Tool. Harnesses optimized with DeepSeek perform best under Full, and those optimized with gpt-oss perform best under +Tool. For DeepSeek, the mean success rate does not increase monotonically as the scope broadens. These results indicate that the effect of modification scope depends on the model; the seed harness's task performance alone does not characterize the underlying model's editing capability.

\subsection{Edit-Induced Execution Crashes}
\label{sec:che:appendix-preliminary-failures}

With all eligible harness regions open, model-generated edits can violate runtime interfaces and prevent valid task execution. The following cases concern changes to middleware and its configuration.

\paragraph{Qwen3-32B.}
In evolution on ALFWorld, Qwen3-32B modified action-validation and completion-detection middleware together with their YAML registrations. The registered keyword arguments were incompatible with the generated constructors, causing all evaluation cases to fail during agent initialization, before model invocation or environment interaction.

\paragraph{Qwen3.5-35B-A3B.}
In evolution on Terminal-Bench 2.1, Qwen3.5-35B-A3B modified verification-enforcement middleware. Incorrect module references, state management, and assumptions about framework message types triggered repeated runtime errors, interrupting the harness execution chain.

These crashes arose from implementation errors in model-generated edits, indicating limitations in preserving runtime compatibility within the permitted regions. The cases motivate aligning the modification scope with demonstrated editing capability, since successful task execution does not by itself establish the ability to modify the harness reliably.

\subsection{Fixed-Patch Replay across Harness States}
\label{sec:che:appendix-preliminary-replay}

For Qwen3-32B and DeepSeek-V4-Flash, we replay Context, Tool, and Middleware patches on \(H_0\), \(H_4\), and \(H_8\). Within each model and component, the patch remains fixed across the three harness states and is applied independently to each snapshot. Patches are not shared across models or components. For a patch \(P\), we measure its gain against the unmodified harness at the same checkpoint on the same evaluation tasks:
\begin{equation}
\label{eq:che:preliminary-replay-gain}
\Delta_{m,P}(t)
=S_m(P(H_t);D)-S_m(H_t;D),
\end{equation}
where \(S_m\) is the task success rate expressed as a percentage for model \(m\), \(H_t\) is the harness at checkpoint \(t\), and \(D\) is the shared evaluation task set. The gain \(\Delta_{m,P}(t)\) is expressed in percentage points (pp). Each comparison measures the change relative to the corresponding unmodified snapshot, rather than comparing absolute scores across snapshots.

\begin{table}[t]
\centering
\small
\setlength{\tabcolsep}{5pt}
\renewcommand{\arraystretch}{1.1}
\begin{tabularx}{\columnwidth}{@{}l*{3}{>{\centering\arraybackslash}X}@{}}
\toprule
\textbf{Patch} & \(\boldsymbol{H_0}\) & \(\boldsymbol{H_4}\) & \(\boldsymbol{H_8}\) \\
\midrule
\rowcolor{chePrelimGroupBg}
\multicolumn{4}{c}{\textbf{Qwen3-32B-thinking}} \\
Context & \chePrelimPos{14.60} & \chePrelimPos{6.93} & \chePrelimPos{5.11} \\
Tool & \chePrelimNeg{12.04} & \chePrelimNeg{2.92} & \chePrelimPos{1.82} \\
Middleware & \chePrelimNeg{14.23} & \chePrelimNeg{6.57} & \chePrelimPos{2.92} \\
\midrule
\rowcolor{chePrelimGroupBg}
\multicolumn{4}{c}{\textbf{DeepSeek-V4-Flash}} \\
Context & \chePrelimPos{3.28} & \chePrelimPos{2.55} & \chePrelimPos{1.82} \\
Tool & \chePrelimPos{1.09} & \chePrelimPos{1.82} & \chePrelimPos{2.92} \\
Middleware & \chePrelimPos{0.68} & \chePrelimPos{4.01} & \chePrelimPos{5.78} \\
\bottomrule
\end{tabularx}
\caption{Paired gains (pp) from replaying a fixed patch per model and component, relative to each unmodified checkpoint. \textcolor{chePrelimPositive}{Green} positive values indicate improvements; \textcolor{chePrelimNegative}{red} negative values indicate declines.}
\label{tab:che:preliminary-replay}
\end{table}

As shown in Table~\ref{tab:che:preliminary-replay}, the Tool and Middleware patches yield negative gains on the initial Qwen3 harness but positive gains on its later snapshot. For DeepSeek, the Context patch yields smaller gains at later checkpoints, whereas the Middleware patch yields a larger gain at the final checkpoint. A patch's outcome on the seed harness therefore need not predict its outcome throughout evolution. These changes arise under fixed model parameters and indicate that editing outcomes depend on the current harness implementation.

\definecolor{cheExpDetailBg}{HTML}{EAF3FF}

\section{Detailed Experimental Configuration}
\label{sec:che:appendix-experiments}

\paragraph{Seed agent.}
\label{sec:che:appendix-experimental-agents}
The seed harness is built on NexAU and provides the task executor with a shell tool. Middleware, skill, and subagent registries are initially empty.

\paragraph{Human-designed harnesses.}
\label{sec:che:appendix-human-harnesses}
We use Codex CLI version \texttt{0.116.0} and OpenCode CLI version \texttt{1.18.35}. Both baselines retain their respective harness implementations and are evaluated directly on Terminal-Bench 2.1 without harness evolution.

\paragraph{Runtime infrastructure.}
\label{sec:che:appendix-experimental-schedule}
Within each evolution run, the task executor, Evolve Agent, and Scope Reviewer use the same backbone model, with parameters fixed throughout evolution. Harbor~\cite{harborframeworkteamHarborFrameworkRunning2026} dispatches and verifies tasks, OpenSandbox~\cite{alibaba2026opensandbox} provides isolated execution environments, and InMemoryTracer records trajectories.

\paragraph{Evolution schedule.}
AHE and SEAMS run for at most 60 evolution iterations. The 89 Terminal-Bench 2.1 tasks are traversed cyclically in a fixed manifest order, with 20 tasks per iteration.

\paragraph{ACE construction and evaluation.}
\label{sec:che:appendix-ace}
Starting from the shared seed harness, ACE runs for at most 60 build iterations and stops earlier if its playbook reaches the official capacity limit of 80,000 tokens. We then evaluate the final harness on the full Terminal-Bench 2.1 benchmark using the repeated-evaluation protocol below. Because ACE does not use the iteration-level paired-evaluation, we report the Pass@1 score of its final harness rather than an intermediate trajectory based on a different evaluation procedure.

\paragraph{Periodic full-benchmark evaluation.}
\label{sec:che:appendix-fulleval}
The evolution curves summarize the Pass@1 score on each iteration's task batch. To assess performance on the complete task set, we evaluate one selected harness from each of AHE and SEAMS on the full Terminal-Bench 2.1 benchmark every 10 evolution iterations. At each evaluation checkpoint, we select a retained harness using a moving average of the Pass@1 score within the current, non-overlapping 10-iteration block (1--10, 11--20, $\ldots$, 51--60). Both the selection statistics and eligible harness versions are restricted to that block. We report the Pass@1 score from each full-benchmark evaluation in Table~\ref{tab:che:periodic-full-evaluation}. For the main comparison and OOD evaluation, we use the harness with the highest full-benchmark Pass@1 score among the evaluated checkpoints for each evolution method and backbone model.

\paragraph{Main-result evaluation.}
\label{sec:che:appendix-main-evaluation}
For each method and backbone model, we evaluate the selected harness configuration three times on the full Terminal-Bench 2.1 benchmark, using one rollout per task in each run. We report the mean Pass@1 score across these three runs in Table~\ref{tab:main-results}.

\paragraph{Hyperparameters.}
\label{sec:che:appendix-experimental-initialization}
\label{sec:che:appendix-experimental-boundary}
\label{sec:che:appendix-experimental-evaluation}
We summarize role-specific limits and execution budgets in Table~\ref{tab:che:experimental-agent-settings} and scope-control hyperparameters in Table~\ref{tab:che:experimental-protocol}.

\begin{table}[t]
\centering
\small
\setlength{\tabcolsep}{4pt}
\renewcommand{\arraystretch}{1.08}
\begin{tabularx}{\columnwidth}{@{}>{\raggedright\arraybackslash}Xr@{}}
\toprule
\textbf{Hyperparameter} & \textbf{Value} \\
\midrule
\rowcolor{cheExpDetailBg}
\multicolumn{2}{c}{\textbf{Task executor}} \\
Maximum generation per turn & 32,000 tokens \\
Maximum model turns & 300 \\
\midrule
\rowcolor{cheExpDetailBg}
\multicolumn{2}{c}{\textbf{Evolve Agent}} \\
Maximum generation per turn & 8,192 tokens \\
Maximum model turns & 500 \\
\midrule
\rowcolor{cheExpDetailBg}
\multicolumn{2}{c}{\textbf{Scope reviewer}} \\
Maximum generation per turn & 8,192 tokens \\
Maximum model turns & 40 \\
\midrule
\rowcolor{cheExpDetailBg}
\multicolumn{2}{c}{\textbf{Evolution and evaluation}} \\
Maximum evolution iterations & 60 \\
Tasks per batch & 20 \\
Rollouts per task per evaluation run & 1 \\
Full-benchmark runs for Table~\ref{tab:main-results} & 3 \\
Concurrent task rollouts & 10 \\
Executor / verifier timeout & 3,600 / 900 s \\
Full-pool evaluation interval & 10 iterations \\
\bottomrule
\end{tabularx}
\caption{\textbf{Agent and runtime settings}. Model-turn limits apply per agent invocation. Timeouts are effective wall-clock limits.}
\label{tab:che:experimental-agent-settings}
\end{table}

\begin{table}[t]
\centering
\small
\setlength{\tabcolsep}{4pt}
\renewcommand{\arraystretch}{1.08}
\begin{tabularx}{\columnwidth}{@{}>{\raggedright\arraybackslash}Xr@{}}
\toprule
\textbf{Hyperparameter} & \textbf{Value} \\
\midrule
\rowcolor{cheExpDetailBg}
\multicolumn{2}{c}{\textbf{Initial scope selection}} \\
Evolvable atomic components & 25 \\
Maximum isolated probes & 25 \\
Concurrent probes & 5 \\
Tasks per probe & 4 \\
Suggested frontier size & 3 atomic components \\
Maximum attempts per atomic component & 2 \\
Paired-gain admission threshold & $\geq 0$ \\
\midrule
\rowcolor{cheExpDetailBg}
\multicolumn{2}{c}{\textbf{Dynamic Scope}} \\
Recent distinct-edit window & 5 \\
Minimum negative outcomes & 3 \\
Contraction score threshold & $\leq -2$ \\
Contraction check interval & 1 iteration \\
Expansion limit per review & 3 units \\
Contraction limit per update & 1 unit \\
Inactivity penalty & Disabled \\
Automatic probation expiry & Disabled \\
\midrule
\rowcolor{cheExpDetailBg}
\multicolumn{2}{c}{\textbf{Candidate retention}} \\
Retention policy & Cumulative \\
Rollback on hard execution crashes & Enabled \\
\bottomrule
\end{tabularx}
\caption{\textbf{Scope settings}. Expansion and contraction limits count dependency units.}
\label{tab:che:experimental-protocol}
\end{table}

\definecolor{cheImplPromptBg}{HTML}{F5F9FF}
\definecolor{cheImplPromptHeadBg}{HTML}{EAF3FF}
\definecolor{cheImplPromptAccent}{HTML}{23496B}
\definecolor{cheImplPromptRule}{HTML}{B2C7D9}
\makeatletter
\setlength{\@fptop}{0pt}
\setlength{\@fpsep}{12pt plus 2pt minus 2pt}
\setlength{\@fpbot}{0pt plus 1fil}
\setlength{\@dblfptop}{0pt}
\setlength{\@dblfpsep}{12pt plus 2pt minus 2pt}
\setlength{\@dblfpbot}{0pt plus 1fil}
\makeatother
\providecommand{\cheImplPromptHeading}[1]{%
    \par\addvspace{5pt}%
    {\color{cheImplPromptAccent}\bfseries #1}\par\nobreak\vspace{1pt}%
}
\providecommand{\cheImplPromptSlot}[1]{%
    \par{\color{cheImplPromptAccent}\itshape [#1]}\par%
}
\providecommand{\cheImplPromptBox}[3]{%
    \begingroup
    \setlength{\fboxsep}{0pt}%
    \setlength{\fboxrule}{0.45pt}%
    \noindent\fcolorbox{cheImplPromptRule}{cheImplPromptBg}{%
        \begin{minipage}{\dimexpr\linewidth-2\fboxrule\relax}
        \colorbox{cheImplPromptHeadBg}{%
            \begin{minipage}{\linewidth}
            \vspace{7pt}
            \hspace*{8pt}\begin{minipage}{\dimexpr\linewidth-16pt\relax}
                \small\color{cheImplPromptAccent}%
                \textbf{#1}\hfill{\scriptsize\textsc{#2}}
            \end{minipage}\par
            \vspace{7pt}
            \end{minipage}%
        }\par\nointerlineskip
        {\color{cheImplPromptRule}\hrule height 0.35pt}
        \vspace{7pt}
        \hspace*{8pt}\begin{minipage}{\dimexpr\linewidth-16pt\relax}
            \footnotesize\raggedright
            \setlength{\parindent}{0pt}%
            \setlength{\parskip}{3pt}%
            #3
        \end{minipage}\par
        \vspace{8pt}
        \end{minipage}%
    }%
    \endgroup
}

\section{Implementation Details}

\subsection{Scope Controller}
\label{sec:che:appendix-controller}

The Scope Controller coordinates implementation and permission updates through deterministic rules. It maintains the current harness, a stable index of atomic components, scope states, and feedback history. At each iteration, the controller verifies and evaluates the candidate, records feedback, applies scheduled freezing, and processes unfreezing requests from the Scope Reviewer. Editable components permit modification, frozen components remain eligible for subsequent readmission, and fixed components are permanently excluded. Budgets and thresholds are specified in Appendix~\ref{sec:che:appendix-experiments}.

\paragraph{Initial probe.}
\label{sec:che:appendix-probes}
During the initial probe stage, implemented as the selected phase, each trial starts from an independent copy of \(H_0\) and permits edits to the currently eligible atomic components. Suggested targets encourage coverage without restricting edits to those targets. The controller compares each candidate with \(H_0\) on the same four tasks and associates the paired outcome with the components identified from the actual diff. Components modified by valid probes with no hard execution failure and nonnegative paired gains qualify for initial admission. We aggregate these components across probes; a subsequent hard execution failure overrides earlier admission evidence and marks the affected components as fixed. Dependency closure and permanent exclusions jointly determine \(S_0\).

\paragraph{Probe coverage and stopping.}
An atomic component is considered covered only after it is modified in a probe with a recorded outcome; listing, reading, or recommending it does not count. Each component participates in at most two completed probe modifications, including positive, tied, negative, and hard-error outcomes. Reaching this limit removes the component from subsequent probes while preserving its existing admission status. Probing stops when the entire evolvable inventory is covered or the probe budget is exhausted. Formal evolution begins if the resulting initial scope is nonempty, even when coverage is incomplete; otherwise, the run terminates without formal evolution.

\paragraph{Editable states and initialization.}
Editable atomic components have two internal states: \emph{probationary} and \emph{active}. During formal evolution, a frozen atomic component first becomes probationary when it is unfrozen, receiving trial write access. It is promoted to active when a subsequent valid edit involving it yields a positive paired gain; a tie leaves it probationary. Both states permit modification and remain subject to freezing.

All probe implementations are discarded. Formal evolution starts from \((H_0,S_0)\), with components selected by the initial probe already active and the probationary set empty. Probe results remain as selection evidence, while feedback windows for formal evolution start afresh.

\paragraph{Candidate verification.}
Before and after editing, the controller snapshots file contents and maps their differences to the stable index of atomic components. It checks atomic component permissions together with file-level coverage. An out-of-bound edit, a protected structural change, or unmapped content causes the entire candidate to be rejected and the input snapshot restored. The controller generates the change manifest from these differences, independently of the agent's report or Git working-tree status; an agent-created commit therefore cannot conceal a modification.

\paragraph{Paired evaluation and retention.}
\label{sec:che:appendix-evaluation}
The input and candidate harnesses are evaluated on identical tasks with the same rollout count per task. The controller verifies task identities, outcome completeness, and score consistency. Formal evolution retains runnable, scope-compliant candidates under valid evaluation even when their paired gains are negative, preserving changes for subsequent refinement. Harness loading failures or batch-wide execution failures unrelated to timeouts trigger rollback and freezing with cooldown for the affected editable components. Ordinary task failures and budget exhaustion remain valid evaluation outcomes. Infrastructure failures or incomplete results invalidate the comparison: the implementation and controller state are restored, and no negative component feedback is recorded.

\paragraph{Recent feedback and freezing.}
\label{sec:che:appendix-feedback}
For each modified atomic component, the controller records feedback of \(+1\), \(0\), or \(-1\) for a positive, tied, or negative paired gain, respectively, alongside the co-edited components and evaluation outcomes. This feedback describes the joint candidate. The controller retains up to five recent distinct edits per component, identified by their before-and-after content fingerprints; a repeated observation replaces the earlier vote. A component qualifies its dependency unit for freezing when its window contains at least three negative outcomes and a net feedback score of at most \(-2\). Every formal iteration, the controller freezes at most one eligible unit, prioritizing the unit with the lowest qualifying member score. Freezing revokes future write access while preserving retained code. Hard execution failures bypass the window and schedule, immediately triggering rollback and freezing with cooldown for the affected components.

\paragraph{Unfreezing, cooldown, and readmission.}
After feedback collection and any scheduled freezing, the Scope Reviewer may request access to up to three dependency units for the next iteration. Unfreezing is considered after each iteration, independently of the periodic freezing schedule. The controller completes implementation and registration dependencies and rejects units containing fixed members or members in cooldown. For example, introducing middleware requires both creation permission and access to its registration domain. Cooldown expiry restores eligibility for review without automatically restoring write access. Admission under a new repair rationale places newly editable components in the probationary state and resets their recent feedback windows and net scores while preserving historical records. This procedure delays readmission after freezing and allows a new attempt when the current harness supports a revised repair rationale.

\subsection{Evolve Agent}
\label{sec:che:appendix-agent}

\paragraph{Evidence-guided diagnosis.}
The Evolve Agent receives the current harness, scope state, batch outcomes, and query interfaces over execution traces. It first inspects batch coverage, then retrieves relevant successful, failed, or exceptional trajectories to examine concrete model and tool events. Same-task trajectory comparisons are available when applicable. Inspection of atomic components exposes current source locations and permissions, while tool-contract inspection grounds changes in the actual runtime interface. The prompt requires verifiable evidence, an expected repair mechanism, alternative explanations, and potential interactions between changes.

\paragraph{Editing interface.}
The agent uses \texttt{edit\_atomic\_leaf} for localized changes and file-editing tools for coherent changes spanning multiple authorized atomic components. New capabilities must account for implementation, registration, interfaces, and usage instructions. When a required dependency is closed, the agent reports the blocked repair for subsequent scope review. Its prompt requests configuration, import, and runtime-contract checks and permits abstention when evidence is insufficient. A final report records the hypotheses, changed files, and validation results; the controller independently verifies the actual changes. Model configuration, verifiers, evaluation artifacts, and controller state remain outside the editable workspace.

We present core excerpts from the Evolve Agent's system prompt and dynamically assembled iteration query in Table~\ref{tab:che:evolve-agent-prompt}. The excerpts follow the paper's terminology while retaining implementation names for tools and schema keys. Runtime fields are replaced with placeholders, and headings organize the excerpts for readability.

\begin{table*}[!tp]
\centering
\cheImplPromptBox{Evolve Agent}{System prompt + iteration query}{%
\begin{minipage}[t]{0.482\linewidth}
\vspace{0pt}\raggedright
\setlength{\parskip}{3pt}
\cheImplPromptHeading{Role and runtime contract}
You are a Harness Evolution Agent. Your job is to improve an Actor's reusable execution Harness through complete, testable improvements. The Actor, benchmark, tool set, and runtime may vary between experiments; discover their real contracts from the current workspace and iteration query instead of assuming a particular benchmark or container layout.

\texttt{\{\{ ws \}\}/} is the only writable Harness workspace.
\texttt{runs/}, evaluation artifacts, controller state, verifiers, model settings, and infrastructure are read-only.

Inspect \texttt{\{\{ ws \}\}/code\_agent.yaml} and its referenced files before proposing a capability. Never assume that a tool, middleware hook, skill loader, or sub-agent exists merely because another Harness used it.

\cheImplPromptHeading{Evidence standard}
Every modification starts as a falsifiable hypothesis, not a conclusion.

1. Identify concrete failed tasks and the earliest trace event that supports a reusable failure pattern.

2. Verify quoted goals, actions, observations, errors, and tool names against raw artifacts before relying on them.

3. Treat the raw batch trajectory environment as authoritative. If any prior prose summary conflicts with a raw trace, discard the summary.

4. State a counterfactual: what paired probation outcome should change if the suspected Harness atomic component is causal?

5. Record disconfirming evidence and plausible alternative causes.

When evidence is insufficient, make no workspace change. It is better to abstain than to turn an unsupported diagnosis into a global Harness rule.

\cheImplPromptHeading{Inspect before editing}
Call \texttt{inspect\_atomic\_leaf} before recommending or modifying an atomic component. It is the authoritative view of source location and current scope status.

Before recommending or modifying a tool description, parameter guidance, or implementation, call \texttt{inspect\_tool\_usage\_contract} for that tool.
\end{minipage}\hfill
\begin{minipage}[t]{0.482\linewidth}
\vspace{0pt}\raggedright
\setlength{\parskip}{3pt}
\cheImplPromptHeading{Atomic change policy}
When the query contains an enforced dynamic modification scope \(S_t\), modify only its active or probationary atomic component IDs.

Several supported hypotheses and cross-component changes may be implemented together when the query permits them. Explain each hypothesis and validate interactions; do not split a working capability into unusable partial edits.

Include the implementation, registration, schema, and instructions required by a capability. If a required atomic component is frozen, describe the missing dependency for the scope review instead of substituting another prompt reminder.

Do not encode task IDs, withheld answers, benchmark-instance paths, or trajectory-specific solutions.

\cheImplPromptHeading{Iteration query: scope and retention}
\cheImplPromptSlot{Batch outcomes and trajectory locations}
\cheImplPromptSlot{Active / probationary atomic components and feedback}
\cheImplPromptSlot{Authoritative controller state}
This is a write-permission scope, not merely a suggestion. Only the active and probationary atomic component IDs below may be modified.

Cumulative evolution: runnable, scope-valid edits are retained, including ties and performance declines, so the next iteration can repair or extend them. Only invalid edits or execution outages roll back immediately. Paired delta updates scope evidence independently.

If the best implementation needs a frozen atomic component, do not edit it. The Harness runs a separate read-only scope review after this candidate is checked; that review can unfreeze the required components for the next round.

A no-edit result is valid. Do not force an unrelated edit merely because the trace implicates a frozen atomic component.

\cheImplPromptHeading{Final report}
Return prose containing:

-- evaluation interpretation, including whether comparisons are paired;

-- verified failure evidence and any evidence you rejected;

-- hypotheses, counterfactuals, and interactions between changes;

-- files changed and why this component level was selected;

-- expected probation improvements and regression risks;

-- validations run, or the reason you abstained from changing the workspace.
\end{minipage}%
}
\caption{\textbf{Evolve Agent prompt excerpts for formal evolution.} System instructions are combined with an iteration-specific query. Wording is aligned with the paper; implementation identifiers are unchanged. General instructions are omitted, and blue italic brackets denote runtime context.}
\label{tab:che:evolve-agent-prompt}
\end{table*}

\subsection{Scope Reviewer}
\label{sec:che:appendix-reviewer}

\paragraph{Review context.}
During formal evolution, the Scope Reviewer runs after candidate verification, paired evaluation, and any scheduled freezing. Its prompt supplies the evolution report, the controller-confirmed retention or rollback outcome, and the inventory of editable and eligible frozen components. The reviewer bases its decision on this supplied context and does not independently retrieve raw trajectories or source files. The controller-confirmed outcome identifies the changes present in the working harness. Using this evidence, the reviewer identifies repairs that require access beyond the current scope and proposes the permissions needed to attempt them. A previously unexplored region does not require prior positive editing feedback for its first admission.

\paragraph{Read-only unfreezing decisions.}
The reviewer submits atomic component identifiers and a rationale through its sole permitted tool, \texttt{submit\_boundary\_expansion}, requesting permission to unfreeze selected components for the next iteration. It returns an empty set when the current scope suffices or evidence is weak. The controller checks eligibility, cooldown and permanent exclusions, dependency closure, and the unfreezing budget. Admission authorizes future edits and cannot retroactively validate an out-of-bound candidate. No additional query, filesystem, or shell tools are used during review, and workspace snapshots additionally verify that review preserves the implementation. Incomplete or unparseable reviews produce no unfreezing. Within each run, the executor, Evolve Agent, and Scope Reviewer share the same fixed backbone model; distinct tool permissions and output contracts separate editing from review.

We show the review-specific instructions in Table~\ref{tab:che:boundary-reviewer-prompt}. The reviewer reuses the shared system prompt with \texttt{evolution\_mode=scope}, which activates a read-only phase override, and receives a separate unfreezing query.

\begin{table*}[!tp]
\centering
\cheImplPromptBox{Scope Reviewer}{Read-only phase + unfreezing query}{%
\begin{minipage}[t]{0.482\linewidth}
\vspace{0pt}\raggedright
\setlength{\parskip}{3pt}
\cheImplPromptHeading{System prompt: read-only phase override}
The normal evolution invocation has already finished. This second invocation cannot edit the completed candidate and cannot retroactively legalize any write. Inspect its result, the current batch evidence, \texttt{atomic\_leaves.json}, and \texttt{modification\_boundary.json}. Decide whether the next iteration needs zero, one, or multiple currently frozen atomic components in probationary \(S_T\). Finish by calling \texttt{submit\_boundary\_expansion} exactly once. An empty \texttt{leaf\_ids} list is a valid decision when the current boundary is sufficient. Do not call \texttt{complete\_task}.

This is the only unfreezing path; freezing and atomic component scores are owned by the controller. Positive, tied, and negative paired outcomes update a touched atomic component by \(+1\), \(0\), and \(-1\) respectively. The controller may require repeated negative results within a recent window before freezing; use the published \texttt{contraction\_evidence} and policy instead of treating a lifetime score as an immediate verdict. A Harness crash freezes affected atomic components immediately. This read-only rule overrides the modification workflow below.

\cheImplPromptHeading{Review query: authoritative context}
This is a read-only controller review, not a second evolution pass. If more detail is needed, inspect the batch trajectory environment provided in \texttt{EVOLVE\_BATCH\_ENVIRONMENT}; do not ask for the original evolution prompt. The authoritative boundary state below embeds the complete active, probationary, and currently eligible frozen atomic component inventory. Frozen atomic components still in cooldown are summarized by count and intentionally have no selectable IDs. Do not search the filesystem for a second copy of that inventory.

The evolve attempt returned:
\cheImplPromptSlot{Evolution report: first 8,000 characters}

The controller then enforced the boundary and paired validation. This outcome is authoritative about the workspace that actually survived:
\cheImplPromptSlot{Controller outcome JSON}

The controller has also applied atomic component scores and deterministic freezing. The current accumulated boundary below is authoritative:
\cheImplPromptSlot{Current boundary JSON}
\end{minipage}\hfill
\begin{minipage}[t]{0.482\linewidth}
\vspace{0pt}\raggedright
\setlength{\parskip}{3pt}
\cheImplPromptHeading{Review query: incremental unfreezing}
Do not describe attempted changes as applied when the controller restored the Champion or when \texttt{post\_check\_changed\_paths} is empty.

Do not modify the workspace and do not replace or reselect \(S_T\). Select only the frozen components to unfreeze for the next iteration, denoted by \(\Delta B^{+}\). Existing active or probationary atomic components remain editable and must not be submitted again. Select the dependencies needed to test the supported improvement hypotheses. Repeated failure of an active prompt rule can justify a runtime mechanism in a frozen component; a new component cannot have positive paired evidence before its first admission.

A \texttt{create:<component>} atomic component is a normal operation type; when a new capability also requires registration or description changes, select the complete coherent set. The only valid tool in this review is \texttt{submit\_boundary\_expansion}; do not call \texttt{edit\_atomic\_leaf}, \texttt{write\_file}, or any general filesystem exploration tool.

\cheImplPromptHeading{Review query: submission}
Call \texttt{submit\_boundary\_expansion} exactly once with zero through \textit{[max\_leaves]} IDs from the \texttt{frozen} list below; every listed ID is currently eligible. Active, probationary, cooldown, unknown, and structural IDs are invalid. Select an empty set when the current boundary is sufficient or the evidence is weak. There is no target size to fill, and unrelated atomic components must not be bundled together.

\cheImplPromptHeading{Termination tool schema}
\texttt{submit\_boundary\_expansion(}\par
\hspace*{1em}\texttt{leaf\_ids: list[str],}\par
\hspace*{1em}\texttt{reason: str)}

\texttt{leaf\_ids}: selected atomic component identifiers.\par
\texttt{reason}: the unfreezing rationale.
\end{minipage}%
}
\caption{\textbf{Scope Reviewer prompt and submission interface.} The phase override and review query use the paper's terminology, retaining implementation identifiers and replacing runtime values with placeholders. Shared system instructions are omitted. The tool schema specifies the structured submission.}
\label{tab:che:boundary-reviewer-prompt}
\end{table*}

\subsection{Atomic Component Decomposition}
\label{sec:che:appendix-atoms}

Model parameters and configuration, task verifiers, and evaluation infrastructure remain fixed. Evolvable content includes system instructions, tools, middleware, skills, subagent configurations, and memory policies. Transient state produced within a task is excluded from evolution across tasks. Our decomposition is designed to be harness-agnostic, defining atomic components through behavioral responsibilities and runtime contracts.

\paragraph{Decomposition procedure.}
We construct the index once from \(H_0\), using component categories as ownership namespaces and separately locatable behavioral responsibilities and runtime contracts as edit units. An entire tool or middleware component is therefore not automatically treated as one atomic component. Explicitly marked behavioral regions take precedence. For unannotated content, deterministic rules partition Markdown into heading-delimited sections, Python into top-level functions, classes, and contiguous module-level segments, and YAML into top-level configuration domains. Heading-free Markdown is retained as a \texttt{root} section. Classes remain intact by default because their methods typically share state; an input schema likewise constitutes one interface contract rather than independently editable fields. The experimental seed contains no explicit region markers, so its inventory follows these structural rules. For example, the shell tool is decomposed into usage guidance, an input contract, command execution, output truncation, and module-level configuration. The heading-free seed system prompt remains one atomic component. An atomic component is thus a checkable unit of editing and feedback, not a claim of irreducible semantics or independent behavioral effects.

Each atomic component records a stable identifier, a source selector, and a content fingerprint. Unannotated identifiers combine the component namespace, relative path, and selector. Subsequent iterations refresh source locations and fingerprints without redefining the permission dimensions. Writable source ranges must not overlap, and protected residual structure is not exposed as an edit target.

The controller checks both atomic component diffs and file-level diffs to detect unauthorized edits, changes to protected structure, and unmapped content. Candidate admission requires compliance with the current modification scope and structural constraints. An atomic component for creation \(\operatorname{create}(c)\) governs assets in category \(c\) that are absent from the initial index, including their subsequent modification and deletion. New content therefore does not require extending \(\mathcal U\).

\paragraph{Experimental inventory.}
We list all \(25\) evolvable atomic components of the NexAU seed used in our Terminal-Bench 2.1 experiments in Table~\ref{tab:che:atom-inventory}: \(17\) correspond to initial implementation regions and \(8\) govern asset creation. The seed contains no skill, middleware, or subagent assets; their creation permissions and initially empty registration domains support subsequent introduction. Memory-file sections contain evolvable policies or knowledge and are distinct from transient memory generated during task execution.

\begin{table*}[!t]
\centering
\footnotesize
\setlength{\tabcolsep}{4pt}
\renewcommand{\arraystretch}{1.12}
\begin{tabularx}{\textwidth}{@{}p{0.035\textwidth}p{0.21\textwidth}p{0.25\textwidth}>{\raggedright\arraybackslash}X@{}}
\toprule
\textbf{No.} & \textbf{Source} & \textbf{Selector / category} & \textbf{Editable responsibility} \\
\midrule
\rowcolor[HTML]{EAF3FF}[0pt][0pt]
\multicolumn{4}{@{}l}{\textit{System rules and registration} (\texttt{system\_rules}; 6 atomic components)} \\
01 & \texttt{systemprompt.md} & \texttt{root} & Task instructions and shell-use conventions. \\
02 & \texttt{code\_agent.yaml} & \texttt{\$.tools} & Tool registration and implementation bindings. \\
03 & \texttt{code\_agent.yaml} & \texttt{\$.middlewares} & Middleware registration and configuration. \\
04 & \texttt{code\_agent.yaml} & \texttt{\$.skills} & Skill registration and configuration. \\
05 & \texttt{code\_agent.yaml} & \texttt{\$.sub\_agents} & Subagent registration and configuration. \\
06 & \texttt{code\_agent.yaml} & \texttt{\$.stop\_tools} & Tool calls that terminate the execution loop. \\
\addlinespace[3pt]
\rowcolor[HTML]{EAF3FF}[0pt][0pt]
\multicolumn{4}{@{}l}{\textit{Tool interfaces} (\texttt{tool\_descriptions}; 2 atomic components)} \\
07 & Shell specification & \texttt{\$.description} & Usage guidance and documented return behavior. \\
08 & Shell specification & \texttt{\$.input\_schema} & Argument definitions, descriptions, and constraints. \\
\addlinespace[3pt]
\rowcolor[HTML]{EAF3FF}[0pt][0pt]
\multicolumn{4}{@{}l}{\textit{Tool implementation} (\texttt{tool\_implementations}; 5 atomic components)} \\
09 & Shell implementation & \texttt{run\_shell\_command} & Command execution, timeouts, and result construction. \\
10 & Shell implementation & \texttt{\_truncate\_shell\_output} & Output truncation and truncation notices. \\
11 & Shell implementation & \texttt{module\_contract} & Imports, default timeout, and output-size thresholds. \\
12 & Tools package & \texttt{module\_contract} & Package initialization (initially comments only). \\
13 & Shell package & \texttt{module\_contract} & Shell-tool imports and public exports. \\
\addlinespace[3pt]
\rowcolor[HTML]{EAF3FF}[0pt][0pt]
\multicolumn{4}{@{}l}{\textit{Long-term memory} (\texttt{long\_term\_memory}; 2 atomic components)} \\
14 & \texttt{LongTermMEMORY.md} & \texttt{long-term-memory} & Guidance on persistent knowledge and retention. \\
15 & \texttt{LongTermMEMORY.md} & \texttt{agent-added-memories} & Persistent knowledge text (initially empty). \\
\addlinespace[3pt]
\rowcolor[HTML]{EAF3FF}[0pt][0pt]
\multicolumn{4}{@{}l}{\textit{Short-term memory} (\texttt{short\_term\_memory}; 2 atomic components)} \\
16 & \texttt{ShortTermMEMORY.md} & \texttt{short-term-memory} & Guidance on task state and session context. \\
17 & \texttt{ShortTermMEMORY.md} & \texttt{agent-added-memories} & Workspace memory text (initially empty). \\
\addlinespace[3pt]
\rowcolor[HTML]{EAF3FF}[0pt][0pt]
\multicolumn{4}{@{}l}{\textit{Creation permissions} (\texttt{create:<category>}; 8 atomic components)} \\
18 & create & \texttt{system\_rules} & New system-rule content. \\
19 & create & \texttt{tool\_descriptions} & New tool specifications. \\
20 & create & \texttt{tool\_implementations} & New tool implementations. \\
21 & create & \texttt{middleware} & New middleware assets. \\
22 & create & \texttt{skills} & New skill assets. \\
23 & create & \texttt{sub\_agents} & New subagent assets. \\
24 & create & \texttt{long\_term\_memory} & New long-term memory content. \\
25 & create & \texttt{short\_term\_memory} & New short-term memory content. \\
\bottomrule
\end{tabularx}
\par\smallskip
\caption{Complete inventory of evolvable atomic components for the NexAU-based seed harness. Rows 1--17 identify initial implementation regions; rows 18--25 govern new content and its subsequent modification or deletion. Implementation IDs take the form \texttt{namespace:path\#selector}; creation IDs are \texttt{create:category}. Required registration dependencies coordinate permissions without merging atomic component identities.}
\label{tab:che:atom-inventory}
\end{table*}

\subsection{Overall Algorithm}
\label{sec:che:appendix-algorithm}

We summarize initial probing and formal evolution in Algorithm~\ref{alg:che:boundary-evolution}. Here, \(\tau\) denotes execution traces, \(\delta\) the paired gain, and \(o\) the candidate outcome after verification and evaluation. Operations follow the controller rules in Appendix~\ref{sec:che:appendix-controller}. An invalid evaluation restores the input state and ends the current probe or iteration without updating scope feedback.

\newcounter{cheImplAlgorithm}
\providecommand{\cheImplAlgLine}[4]{%
    {\scriptsize #1:} & \hspace*{#2em}#3 & #4 \\
}
\providecommand{\cheImplAlgNote}[1]{%
    \mbox{\footnotesize\color{black!55}\(\triangleright\)\,\textit{#1}}%
}
\begin{table*}[!t]
\centering
\begingroup
\small
\setlength{\tabcolsep}{0pt}
\renewcommand{\arraystretch}{0.98}
\setlength{\extrarowheight}{0pt}
\setlength{\aboverulesep}{2pt}
\setlength{\belowrulesep}{2pt}
\arrayrulecolor{black}
\refstepcounter{cheImplAlgorithm}
\label{alg:che:boundary-evolution}
\begin{tabularx}{\textwidth}{@{}r@{\hspace{0.55em}}>{\raggedright\arraybackslash}X@{\hspace{0.8em}}l@{}}
\toprule[0.8pt]
\multicolumn{3}{@{}l@{}}{\textbf{Algorithm~\thecheImplAlgorithm}\quad Harness Self-Evolution with Adaptive Modification Scope} \\
\midrule[0.35pt]
\multicolumn{3}{@{}p{\textwidth}@{}}{\textbf{Require:} Fixed model \(M\), seed harness \(H_0\), probe budget \(K\), evolution budget \(T\).} \\
\multicolumn{3}{@{}p{\textwidth}@{}}{\textbf{Ensure:} Evolved harness \(H_T\) and modification scope \(S_T\).} \\
\addlinespace[2pt]
\rowcolor{cheImplPromptHeadBg}[0pt][0pt]
\multicolumn{3}{@{}l@{}}{\textbf{Initial probe}} \\
\cheImplAlgLine{1}{0}{\(\mathcal U\gets\operatorname{Decompose}(H_0);\quad S_0,L\gets\varnothing\)}{}
\cheImplAlgLine{2}{0}{\textbf{for} \(p=1,\ldots,K\) \textbf{do}}{}
\cheImplAlgLine{3}{1}{\(E\gets\operatorname{Eligible}(\mathcal U,L);\quad D\gets\operatorname{ProbeBatch}(p)\)}{\cheImplAlgNote{Exclude fixed/capped components}}
\cheImplAlgLine{4}{1}{\((y,\tau)\gets\operatorname{Execute}(H_0,D)\)}{}
\cheImplAlgLine{5}{1}{\(\widetilde H\gets\operatorname{Evolve}(\operatorname{Copy}(H_0),\tau,E)\)}{\cheImplAlgNote{Fresh \(H_0\) per probe}}
\cheImplAlgLine{6}{1}{\((C,\delta,o)\gets\operatorname{AssessProbe}(H_0,\widetilde H,D,E,y)\)}{\cheImplAlgNote{Actual diff; paired evaluation}}
\cheImplAlgLine{7}{1}{\textbf{if} \(o=\mathrm{hardError}\) \textbf{then} \(L\gets L\cup C;\ S_0\gets S_0\setminus C\)}{\cheImplAlgNote{Permanent exclusion}}
\cheImplAlgLine{8}{1}{\textbf{else if} \(o=\mathrm{valid}\) and \(\delta\geq0\) \textbf{then} \(S_0\gets S_0\cup C\)}{\cheImplAlgNote{Admit nonnegative gains}}
\cheImplAlgLine{9}{1}{\textbf{end if}}{}
\cheImplAlgLine{10}{1}{\(\operatorname{RecordProbe}(C,o);\quad\operatorname{Discard}(\widetilde H)\)}{\cheImplAlgNote{Keep evidence, discard code}}
\cheImplAlgLine{11}{1}{\textbf{if} \(\operatorname{Covered}(\mathcal U)\) \textbf{or} \(p=K\) \textbf{then break}}{}
\cheImplAlgLine{12}{0}{\textbf{end for}}{}
\cheImplAlgLine{13}{0}{\textbf{assert} \(S_0\setminus L\neq\varnothing\)}{\cheImplAlgNote{Require an admitted component}}
\cheImplAlgLine{14}{0}{\(S_0\gets\operatorname{cl}(S_0)\setminus L\)}{\cheImplAlgNote{Start evolution from \(H_0\)}}
\addlinespace[3pt]
\rowcolor{cheImplPromptHeadBg}[0pt][0pt]
\multicolumn{3}{@{}l@{}}{\textbf{Adaptive Scope evolution}} \\
\cheImplAlgLine{15}{0}{\textbf{for} \(t=0,\ldots,T-1\) \textbf{do}}{}
\cheImplAlgLine{16}{1}{\(D_t\gets\operatorname{NextBatch}();\quad(y_t,\tau_t)\gets\operatorname{Execute}(H_t,D_t)\)}{}
\cheImplAlgLine{17}{1}{\(\widetilde H_t\gets\operatorname{Evolve}(H_t,\tau_t,S_t)\)}{\cheImplAlgNote{Edit within \(S_t\)}}
\cheImplAlgLine{18}{1}{\((C_t,\delta_t,o_t)\gets\operatorname{Assess}(H_t,\widetilde H_t,D_t,S_t,y_t)\)}{\cheImplAlgNote{Check \(C_t\subseteq S_t\); paired feedback}}
\cheImplAlgLine{19}{1}{\(H_{t+1}\gets\operatorname{RetainOrRestore}(H_t,\widetilde H_t,o_t)\)}{\cheImplAlgNote{Keep runnable edits even if \(\delta_t<0\)}}
\cheImplAlgLine{20}{1}{\(\operatorname{UpdateFeedback}(C_t,\delta_t,o_t)\)}{}
\cheImplAlgLine{21}{1}{\(R_t\gets\operatorname{Freeze}(S_t)\)}{\cheImplAlgNote{Crash/repeated harm; cooldown}}
\cheImplAlgLine{22}{1}{\(Q_t\gets\operatorname{Review}(H_{t+1},\tau_t,o_t,S_t\setminus R_t)\)}{\cheImplAlgNote{Read-only unfreezing review}}
\cheImplAlgLine{23}{1}{\(E_t^+\gets\operatorname{Admit}(Q_t)\)}{\cheImplAlgNote{Eligibility and dependencies}}
\cheImplAlgLine{24}{1}{\(S_{t+1}\gets(S_t\setminus R_t)\cup E_t^+\)}{\cheImplAlgNote{Probationary access}}
\cheImplAlgLine{25}{0}{\textbf{end for}}{}
\cheImplAlgLine{26}{0}{\textbf{return} \((H_T,S_T)\)}{}
\bottomrule[0.8pt]
\end{tabularx}
\endgroup
\end{table*}

\section{Further Analysis}
\label{sec:che:further-analysis}

\subsection{Evolution Trajectory Details}
\label{sec:che:appendix-trajdetail}

\paragraph{Trajectory interpretation.}
We compare the trajectories of harnesses evolved with SEAMS and AHE under each of the three backbone models in Figure~\ref{fig:che:training_curves}. Each iteration uses 20 tasks, and the curves summarize the Pass@1 score on the corresponding task batches. The periodic evaluations below assess selected harnesses on the complete benchmark, complementing the batch-level trajectories.

\paragraph{Periodic full-benchmark results.}
We report the Pass@1 score on the full benchmark for each selected harness in Table~\ref{tab:che:periodic-full-evaluation}, following the selection protocol in Appendix~\ref{sec:che:appendix-fulleval}. Iteration labels identify evaluation checkpoints, which may differ from the iterations that produced the selected harnesses. For each backbone model, we compare AHE- and SEAMS-evolved harnesses at the same checkpoints, with the seed harness and final ACE harness as fixed references.

\begin{table}[!htbp]
    \centering
    \small
    \setlength{\tabcolsep}{2pt}
    \renewcommand{\arraystretch}{1.15}
    \definecolor{cheFurtherModelBg}{HTML}{FEF2EA}
    \definecolor{cheFurtherOursBg}{HTML}{EAF3FF}
    \newcommand{\cheFurtherRowBg}[1]{%
        \leavevmode
        \rlap{\textcolor{#1}{%
            \rule[-\dp\csname @arstrutbox\endcsname]{\columnwidth}{%
                \dimexpr\ht\csname @arstrutbox\endcsname+\dp\csname @arstrutbox\endcsname\relax}%
        }}%
    }
    \begin{tabularx}{\columnwidth}{@{}l*{6}{>{\centering\arraybackslash}X}@{}}
        \toprule
        & \multicolumn{6}{c}{\textbf{Iteration}} \\
        \cmidrule(l){2-7}
        \textbf{Method} & \textbf{10} & \textbf{20} & \textbf{30} & \textbf{40} & \textbf{50} & \textbf{60} \\
        \midrule
        \multicolumn{7}{@{}l@{}}{\cheFurtherRowBg{cheFurtherModelBg}\makebox[\columnwidth][c]{\textbf{DeepSeek-V4-Flash-0731}}} \\
        Seed Harness & \multicolumn{6}{c}{58.43} \\
        ACE & \multicolumn{6}{c}{65.17} \\
        AHE & 56.18 & 57.30 & \textbf{62.92} & 66.29 & 64.04 & 60.67 \\
        \cheFurtherRowBg{cheFurtherOursBg}\textbf{Ours} & \textbf{59.55} & \textbf{62.92} & \textbf{62.92} & \textbf{69.66} & \textbf{66.29} & \textbf{62.92} \\
        \midrule
        \multicolumn{7}{@{}l@{}}{\cheFurtherRowBg{cheFurtherModelBg}\makebox[\columnwidth][c]{\textbf{Muse-Glimmer-30B-high}}} \\
        Seed Harness & \multicolumn{6}{c}{35.96} \\
        ACE & \multicolumn{6}{c}{39.33} \\
        AHE & \textbf{43.82} & 43.82 & 40.45 & 42.70 & 39.33 & \textbf{39.33} \\
        \cheFurtherRowBg{cheFurtherOursBg}\textbf{Ours} & 42.70 & \textbf{44.94} & \textbf{47.19} & \textbf{47.19} & \textbf{43.82} & \textbf{39.33} \\
        \midrule
        \multicolumn{7}{@{}l@{}}{\cheFurtherRowBg{cheFurtherModelBg}\makebox[\columnwidth][c]{\textbf{Qwen3.5-35B-A3B-thinking}}} \\
        Seed Harness & \multicolumn{6}{c}{24.72} \\
        ACE & \multicolumn{6}{c}{28.09} \\
        AHE & 12.36 & 26.97 & 12.36 & 15.73 & 25.84 & 24.72 \\
        \cheFurtherRowBg{cheFurtherOursBg}\textbf{Ours} & \textbf{22.47} & \textbf{29.21} & \textbf{32.58} & \textbf{30.34} & \textbf{29.21} & \textbf{30.34} \\
        \bottomrule
    \end{tabularx}
    \caption{The Pass@1 score (\%) on the full Terminal-Bench 2.1 benchmark at successive evaluation checkpoints. Seed Harness and ACE are fixed references. Bold marks the higher value between AHE and SEAMS for the same model and checkpoint, including ties. Harness-selection details are provided in Appendix~\ref{sec:che:appendix-fulleval}.}
    \label{tab:che:periodic-full-evaluation}
\end{table}

\paragraph{Evolution stability.}
Across three backbones, we observed no execution
crashes in 180 SEAMS iterations. AHE recorded
crashes in 27 of 180 iterations (15.00\%,
Table~\ref{tab:che:stability}).
The gap was largest on Qwen3.5, where AHE
experienced crashes in 22 of 60 iterations and
its smoothed batch Pass@1 fell to near zero
for several iterations
(Figure~\ref{fig:che:training_curves}).

To account for differences in batch difficulty,
we also compared the two methods at six
checkpoints per backbone on the same 89 tasks.
SEAMS achieved higher mean Pass@1 on all three
backbones and fell below the seed harness at
only 1 of 18 checkpoints, compared with 5 of 18
for AHE (Appendix~\ref{sec:che:appendix-trajdetail}).

\begin{table}[!htbp]
\centering
\small
\setlength{\tabcolsep}{3pt}
\renewcommand{\arraystretch}{1.16}
\begin{tabular}{@{}llrrr@{}}
\toprule
\textbf{Model} & \textbf{Method}
& \shortstack{\textbf{Mean}\\\textbf{Pass@1}\,$\uparrow$}
& \shortstack{\textbf{Below}\\\textbf{seed}\,$\downarrow$}
& \textbf{Crash rate}\,$\downarrow$ \\
\midrule
Qwen3.5 & AHE & 19.7 & 3/6 & 22/60 (36.67\%) \\
\rowcolor{cheExpOursBg}
& \textbf{SEAMS} & \textbf{29.0}
& \textbf{1/6} & \textbf{0/60 (0.00\%)} \\
\midrule
Muse & AHE & 41.6 & \textbf{0/6} & 4/60 (6.67\%) \\
\rowcolor{cheExpOursBg}
& \textbf{SEAMS} & \textbf{44.2}
& \textbf{0/6} & \textbf{0/60 (0.00\%)} \\
\midrule
DeepSeek & AHE & 61.2 & 2/6 & 1/60 (1.67\%) \\
\rowcolor{cheExpOursBg}
& \textbf{SEAMS} & \textbf{64.0}
& \textbf{0/6} & \textbf{0/60 (0.00\%)} \\
\midrule
All & AHE & 40.8 & 5/18 & 27/180 (15.00\%) \\
\rowcolor{cheExpOursBg}
& \textbf{SEAMS} & \textbf{45.8}
& \textbf{1/18} & \textbf{0/180 (0.00\%)} \\
\bottomrule
\end{tabular}
\caption{Evolution stability on Terminal-Bench 2.1.
Mean Pass@1 (\%) and below-seed counts use six
full-benchmark checkpoints per backbone.
Crash rate gives the fraction of iterations with
a recorded execution crash.
Bold marks the better value for each pair,
including ties.}
\label{tab:che:stability}
\end{table}

\subsection{Evolution Token Breakdown}
\label{sec:che:appendix-token-breakdown}

\begin{table}[!htbp]
    \centering
    \small
    \setlength{\tabcolsep}{3pt}
    \renewcommand{\arraystretch}{1.15}
    \definecolor{cheTokenHeaderBg}{HTML}{EAF3FF}
    \begin{tabularx}{\columnwidth}{@{}>{\raggedright\arraybackslash}Xrrr@{}}
        \toprule
        \rowcolor{cheTokenHeaderBg}
        \textbf{Stage} & \textbf{DeepSeek} & \textbf{Qwen3.5} & \textbf{Muse} \\
        \midrule
        Execution & 45.13 & 43.89 & 46.28 \\
        Evolve & 20.72 & 18.01 & 20.91 \\
        Scope review & 0.22 & 0.17 & 0.48 \\
        Paired evaluation & 22.89 & 31.41 & 18.08 \\
        Initial probe (amortized) & 11.04 & 6.52 & 14.25 \\
        \bottomrule
    \end{tabularx}
    \caption{Stage-wise shares (\%) of SEAMS's average token consumption per evolution iteration. The cost of the initial probe stage is amortized across evolution iterations. We use the model configurations specified in Table~\ref{tab:main-results}.}
    \label{tab:che:evolution-token-breakdown}
\end{table}

We decompose SEAMS's average per-iteration token consumption by stage in Table~\ref{tab:che:evolution-token-breakdown}. Execution accounts for the largest individual share, at 43.89--46.28\%. Together, execution and paired evaluation account for 64.36--75.30\%, while the Evolve Agent consumes 18.01--20.91\% to generate candidate modifications. Scope review contributes only 0.17--0.48\%. The initial probe stage accounts for an amortized 6.52--14.25\%, with the largest share in the Muse run. Thus, task execution, candidate generation, and validation dominate token consumption, whereas ongoing scope review adds a small direct token cost.

\subsection{Evolved Harness Changes}
\label{sec:che:appendix-harness-difference}

\definecolor{cheHarnessDiffModelBg}{HTML}{FEF2EA}
\definecolor{cheHarnessDiffTotalBg}{HTML}{EAF3FF}
\newcommand{\cheHarnessDiffRowBg}[1]{%
    \leavevmode
    \rlap{\textcolor{#1}{%
        \rule[-\dp\csname @arstrutbox\endcsname]{\columnwidth}{%
            \dimexpr\ht\csname @arstrutbox\endcsname+\dp\csname @arstrutbox\endcsname\relax}%
    }}%
}

\paragraph{DeepSeek-V4-Flash-0731.}
The selected SEAMS-evolved harness for DeepSeek modifies five existing files and adds seventeen relative to the seed. We summarize the component-level changes in Table~\ref{tab:che:harness-diff-deepseek}. The system prompt specifies deliverable requirements, specification priorities, and verification procedures; the shell adds command-length and output limits, timing feedback, and finalization checks. The configuration registers eleven middleware components for empty-response recovery, context management, loop detection, time-budget warnings, and deliverable checks, together with a new \texttt{finish\_task} stopping tool. These changes coordinate instructions, executable logic, and runtime registration to address recurring execution problems at multiple levels. As shown in Tables~\ref{tab:main-results} and~\ref{tab:swebench-verified}, this harness achieves the highest Pass@1 score on Terminal-Bench 2.1 and the highest resolution rate on SWE-bench Verified among the compared harnesses using DeepSeek, with the lowest execution token consumption on both benchmarks. The lower Pass@1 score under the fixed-scope ablation further supports the value of adapting edit access during this evolution process.

\begin{table}[!htbp]
    \centering
    \small
    \setlength{\tabcolsep}{3pt}
    \renewcommand{\arraystretch}{1.15}
    \begin{tabularx}{\columnwidth}{@{}>{\raggedright\arraybackslash}Xr@{}}
        \toprule
        \multicolumn{2}{@{}l@{}}{\cheHarnessDiffRowBg{cheHarnessDiffModelBg}\makebox[\columnwidth][c]{\textbf{DeepSeek-V4-Flash-0731}}} \\
        \midrule
        \textbf{Atomic component} & \textbf{Git diff} \\
        \midrule
        \texttt{create:middleware} & \texttt{+2353 / -0} \\
        \texttt{create:tool\_descriptions} & \texttt{+34 / -0} \\
        \texttt{create:tool\_implementations} & \texttt{+25 / -0} \\
        \texttt{code\_agent.yaml}\allowbreak\texttt{\#\$.middlewares} & \texttt{+66 / -1} \\
        \texttt{code\_agent.yaml}\allowbreak\texttt{\#\$.stop\_tools} & \texttt{+1 / -1} \\
        \texttt{code\_agent.yaml}\allowbreak\texttt{\#\$.tools} & \texttt{+3 / -0} \\
        \texttt{systemprompt.md}\allowbreak\texttt{\#root} & \texttt{+49 / -2} \\
        \texttt{run\_shell\_command.tool.yaml}\allowbreak\texttt{\#\$.description} & \texttt{+53 / -5} \\
        \texttt{run\_shell\_command.tool.yaml}\allowbreak\texttt{\#\$.input\_schema} & \texttt{+70 / -1} \\
        \texttt{tools/shell\_tools/\_\_init\_\_.py}\allowbreak\texttt{\#module\_contract} & \texttt{+2 / -1} \\
        \texttt{run\_shell\_command.py}\allowbreak\texttt{\#\_truncate\_shell\_output} & \texttt{+16 / -19} \\
        \texttt{run\_shell\_command.py}\allowbreak\texttt{\#module\_contract} & \texttt{+12 / -5} \\
        \texttt{run\_shell\_command.py}\allowbreak\texttt{\#run\_shell\_command} & \texttt{+263 / -9} \\
        \midrule
        \cheHarnessDiffRowBg{cheHarnessDiffTotalBg}\textbf{Total: 13 atomic components} & \textbf{+2947 / -44} \\
        \bottomrule
    \end{tabularx}
    \caption{Atomic component changes in the selected SEAMS-evolved harness for DeepSeek relative to the seed. Git diff reports added ($+$) and deleted ($-$) lines.}
    \label{tab:che:harness-diff-deepseek}
\end{table}

\paragraph{Muse-Glimmer-30B-high.}
The selected SEAMS-evolved harness for Muse modifies five existing files---the system prompt, both memory files, the shell tool description, and the shell implementation---without adding files. We summarize these changes in Table~\ref{tab:che:harness-diff-muse}. Prompts and memory templates emphasize targeted reads, pagination, small batches, and compact summaries. The shell strengthens output truncation and revises foreground and background result handling. For multiline outputs exceeding 100,000 characters, the truncation function retains at most the last 50 lines, each limited to 200 characters; a separate foreground-return branch replaces outputs exceeding 1,000 characters with a placeholder. The instructions guide selective retrieval, while the tool implementation constrains the volume returned by individual calls. As shown in Tables~\ref{tab:main-results} and~\ref{tab:swebench-verified}, this harness incurs more execution tokens than the seed and AHE-evolved harnesses, while achieving the highest Pass@1 score on Terminal-Bench 2.1 and the highest resolution rate on SWE-bench Verified.

\begin{table}[!htbp]
    \centering
    \small
    \setlength{\tabcolsep}{3pt}
    \renewcommand{\arraystretch}{1.15}
    \begin{tabularx}{\columnwidth}{@{}>{\raggedright\arraybackslash}Xr@{}}
        \toprule
        \multicolumn{2}{@{}l@{}}{\cheHarnessDiffRowBg{cheHarnessDiffModelBg}\makebox[\columnwidth][c]{\textbf{Muse-Glimmer-30B-high}}} \\
        \midrule
        \textbf{Atomic component} & \textbf{Git diff} \\
        \midrule
        \texttt{LongTermMEMORY.md}\allowbreak\texttt{\#agent-added-memories} & \texttt{+15 / -0} \\
        \texttt{ShortTermMEMORY.md}\allowbreak\texttt{\#agent-added-memories} & \texttt{+10 / -0} \\
        \texttt{ShortTermMEMORY.md}\allowbreak\texttt{\#short-term-memory} & \texttt{+15 / -1} \\
        \texttt{systemprompt.md}\allowbreak\texttt{\#root} & \texttt{+24 / -7} \\
        \texttt{run\_shell\_command.tool.yaml}\allowbreak\texttt{\#\$.description} & \texttt{+1 / -20} \\
        \texttt{run\_shell\_command.py}\allowbreak\texttt{\#\_truncate\_shell\_output} & \texttt{+9 / -6} \\
        \texttt{run\_shell\_command.py}\allowbreak\texttt{\#module\_contract} & \texttt{+8 / -4} \\
        \texttt{run\_shell\_command.py}\allowbreak\texttt{\#run\_shell\_command} & \texttt{+20 / -15} \\
        \midrule
        \cheHarnessDiffRowBg{cheHarnessDiffTotalBg}\textbf{Total: 8 atomic components} & \textbf{+102 / -53} \\
        \bottomrule
    \end{tabularx}
    \caption{Atomic component changes in the selected SEAMS-evolved harness for Muse relative to the seed. Git diff reports added ($+$) and deleted ($-$) lines.}
    \label{tab:che:harness-diff-muse}
\end{table}

\paragraph{Qwen3.5-35B-A3B-thinking.}
The selected SEAMS-evolved harness for Qwen3.5 modifies five atomic components spanning \texttt{systemprompt.md}, the shell tool description and input schema, \texttt{ShortTermMEMORY.md}, and newly created system rules (\texttt{create:system\_rules}), as detailed in Table~\ref{tab:che:harness-diff-qwen}. It preserves the seed's shell implementation and agent runtime configuration. The prompt, system rules, and tool specification guide repeated-command detection, failed-approach logging, strategy switching, polling limits, background execution, and completion verification, while the short-term memory template tracks the task goal, progress, next actions, and unsuccessful approaches. These changes refine tool-use guidance and task-state tracking within a focused set of instructional, schema, and memory components. As shown in Table~\ref{tab:che:ablations}, SEAMS achieves a higher Pass@1 score than the variants without initial probe or with a fixed scope under the same Qwen3.5 model. The selected harness also improves task performance and reduces execution token consumption relative to the Qwen3.5 seed harness on both benchmarks.

\begin{table}[!htbp]
    \centering
    \small
    \setlength{\tabcolsep}{3pt}
    \renewcommand{\arraystretch}{1.15}
    \begin{tabularx}{\columnwidth}{@{}>{\raggedright\arraybackslash}Xr@{}}
        \toprule
        \multicolumn{2}{@{}l@{}}{\cheHarnessDiffRowBg{cheHarnessDiffModelBg}\makebox[\columnwidth][c]{\textbf{Qwen3.5-35B-A3B-thinking}}} \\
        \midrule
        \textbf{Atomic component} & \textbf{Git diff} \\
        \midrule
        \texttt{create:system\_rules} & \texttt{+456 / -0} \\
        \texttt{ShortTermMEMORY.md}\allowbreak\texttt{\#short-term-memory} & \texttt{+23 / -1} \\
        \texttt{systemprompt.md}\allowbreak\texttt{\#root} & \texttt{+25 / -4} \\
        \texttt{run\_shell\_command.tool.yaml}\allowbreak\texttt{\#\$.description} & \texttt{+241 / -0} \\
        \texttt{run\_shell\_command.tool.yaml}\allowbreak\texttt{\#\$.input\_schema} & \texttt{+6 / -4} \\
        \midrule
        \cheHarnessDiffRowBg{cheHarnessDiffTotalBg}\textbf{Total: 5 atomic components} & \textbf{+751 / -9} \\
        \bottomrule
    \end{tabularx}
    \caption{Atomic component changes in the selected SEAMS-evolved harness for Qwen3.5 relative to the seed. Git diff reports added ($+$) and deleted ($-$) lines.}
    \label{tab:che:harness-diff-qwen}
\end{table}

\subsection{Scope Dynamics}
\label{sec:che:appendix-boundary-dy}

We detail the permission updates underlying Figure~\ref{fig:che:boundary-dynamics}. Within the editable scope, atomic components are either \emph{probationary} or \emph{active}. When a frozen atomic component is unfrozen, it first becomes probationary, receiving trial write access; it is promoted to active when a subsequent valid edit involving it yields a positive paired gain. A tie does not trigger promotion. Both states permit modification, so promotion does not change scope size. Init. denotes the scope selected by the initial probe, whose components start as active. States are reported after each update through iteration 60. In the tables, Unfreeze grants probationary access, Freeze temporarily revokes access, and Promote changes probationary status to active.

\paragraph{DeepSeek-V4-Flash-0731.}
The initial probe stage selects 21 of the 25 atomic components listed in Table~\ref{tab:che:atom-inventory}, all initially active. These comprise 14 existing regions: the system prompt; middleware, skill, subagent, and tool registration fields; both long-term memory sections; the shell description and input schema; and all five atomic components of the tool implementation. The remaining seven permissions govern creation of long-term memory assets, middleware, skills, subagents, system rules, tool descriptions, and tool implementations.

We summarize the subsequent permission updates in Table~\ref{tab:che:boundary-events-deepseek}. At iteration 11, the controller grants probationary access to the \texttt{stop\_tools} field in \texttt{code\_agent.yaml} to address repeated tool calls after task completion, increasing the scope to 22 atomic components. Successive freezes reduce it to 17 by iteration 45. Later updates restore access to selected regions in response to new repair needs. At iteration 50, positive paired feedback promotes the stopping-tool registration component to active status, while the system-prompt root is unfrozen to reconcile existing instructions with \texttt{finish\_task}. At iteration 57, the prompt root becomes active, and middleware creation and registration are jointly unfrozen to permit further runtime refinement, including context management. The run ends at iteration 60 with 18 active and two probationary components.

\begin{table}[!htbp]
    \centering
    \small
    \setlength{\tabcolsep}{3pt}
    \renewcommand{\arraystretch}{1.15}
    \begin{tabularx}{\columnwidth}{@{}l>{\raggedright\arraybackslash}Xrrr@{}}
        \toprule
        \textbf{Iter.} & \textbf{Permission update} & \textbf{A} & \textbf{P} & \(\lvert S_t\rvert\) \\
        \midrule
        Init.--10 & Initial scope & 21 & 0 & 21 \\
        11 & Unfreeze stopping-tool registration & 21 & 1 & 22 \\
        21 & Freeze shell description & 20 & 1 & 21 \\
        24 & Freeze system-prompt root & 19 & 1 & 20 \\
        33 & Freeze shell module contract & 18 & 1 & 19 \\
        45 & Freeze middleware creation and registration & 16 & 1 & 17 \\
        50 & Promote stopping-tool registration; unfreeze prompt root & 17 & 1 & 18 \\
        57 & Promote prompt root; unfreeze middleware creation and registration & 18 & 2 & 20 \\
        58--60 & Unchanged & 18 & 2 & 20 \\
        \bottomrule
    \end{tabularx}
    \caption{DeepSeek scope updates through iteration 60. A and P count active and probationary atomic components after each update; \(\lvert S_t\rvert=\mathrm{A}+\mathrm{P}\). Promotion changes status without enlarging the editable scope.}
    \label{tab:che:boundary-events-deepseek}
\end{table}

This trajectory illustrates how SEAMS reallocates edit access as the harness evolves. Middleware creation and registration are frozen and unfrozen together, coordinating implementation and integration permissions. Freezing preserves existing middleware and restricts only subsequent edits. Although the final scope contains one fewer component than the initial scope, its composition differs: stopping-tool configuration becomes editable, while the shell description and module contract remain frozen. The prompt and middleware regions regain access when new coordination needs arise. As shown in Table~\ref{tab:che:ablations}, SEAMS also achieves a higher Pass@1 score than its fixed-scope variant with DeepSeek. The ablation and permission records jointly support adapting scope to execution feedback and the current implementation.

\paragraph{Muse-Glimmer-30B-high.}
The initial probe stage selects six of the 25 atomic components listed in Table~\ref{tab:che:atom-inventory}, all initially active: the agent-added sections of long- and short-term memory, the main short-term memory section, the system-prompt root, the shell tool description, and the shell module contract. This initial scope covers instructional text, memory, and existing module-level configuration, while leaving creation permissions, runtime registration fields, and the two shell functions outside the scope.
We report the subsequent permission updates in Table~\ref{tab:che:boundary-events-muse}. At iteration 2, the controller unfreezes the shell output-truncation and command-execution functions to explore runtime controls on context growth. Both become active following positive paired feedback at iteration 10. The scope also expands to include long-term memory, the shell input schema, registration fields, and creation permissions for middleware, skills, tools, subagents, and system rules. By iteration 27, it contains 21 atomic components: eight active and thirteen probationary. The probationary components provide opportunities for further editing, with promotion contingent on subsequent positive paired feedback.

The later trajectory shows selective freezing and unfreezing. At iteration 30, the controller freezes the atomic component for agent-added short-term memory: three of the four recent distinct candidates involving this atomic component have negative paired outcomes, yielding a net feedback score of \(-2\). This evidence concerns candidate edits involving the atomic component, rather than its isolated causal effect. The system-prompt root is frozen at iteration 37, unfrozen at 42, and frozen again at 49. Tool registration is frozen at iteration 40, followed by middleware registration at 55. The scope then remains at 17 atomic components through iteration 60.

\begin{table}[!htbp]
    \centering
    \small
    \setlength{\tabcolsep}{3pt}
    \renewcommand{\arraystretch}{1.15}
    \begin{tabularx}{\columnwidth}{@{}l>{\raggedright\arraybackslash}Xrrr@{}}
        \toprule
        \textbf{Iter.} & \textbf{Permission update} & \textbf{A} & \textbf{P} & \(\lvert S_t\rvert\) \\
        \midrule
        Init.--1 & Initial scope & 6 & 0 & 6 \\
        2 & Unfreeze shell truncation and execution functions & 6 & 2 & 8 \\
        4 & Unfreeze long-term memory main section and shell input schema & 6 & 4 & 10 \\
        9 & Unfreeze middleware and tool registration & 6 & 6 & 12 \\
        10 & Promote both shell functions; unfreeze middleware creation and skill registration & 8 & 6 & 14 \\
        20 & Unfreeze skill creation and stopping-tool registration & 8 & 8 & 16 \\
        25 & Unfreeze tool-description and tool-implementation creation & 8 & 10 & 18 \\
        27 & Unfreeze subagent creation and registration, and system-rule creation & 8 & 13 & 21 \\
        30 & Freeze short-term memory agent-added section & 7 & 13 & 20 \\
        37 & Freeze system-prompt root & 6 & 13 & 19 \\
        40 & Freeze tool registration & 6 & 12 & 18 \\
        42 & Unfreeze system-prompt root & 6 & 13 & 19 \\
        49 & Freeze system-prompt root & 6 & 12 & 18 \\
        55--60 & Freeze middleware registration at 55; unchanged thereafter & 6 & 11 & 17 \\
        \bottomrule
    \end{tabularx}
    \caption{Muse scope updates through iteration 60. A and P count active and probationary atomic components after each update; \(\lvert S_t\rvert=\mathrm{A}+\mathrm{P}\).}
    \label{tab:che:boundary-events-muse}
\end{table}

The Muse run illustrates progressive scope expansion followed by feedback-based restriction. Edits involving the newly unfrozen shell functions receive positive paired feedback, whereas repeated negative outcomes involving short-term memory lead to freezing of the corresponding component. The prompt root's repeated freezing and unfreezing demonstrate that restored access remains subject to reassessment. As shown in Table~\ref{tab:che:harness-diff-muse}, the selected harness's retained changes remain concentrated in instructions, memory, and shell behavior despite access to additional component types during evolution. The scope records describe the available edit targets, while the harness diff identifies the changes retained in the selected configuration.

\paragraph{Qwen3.5-35B-A3B-thinking.}
The initial probe stage selects three of the 25 atomic components listed in Table~\ref{tab:che:atom-inventory}, all initially active: the root section of \texttt{systemprompt.md}, the \texttt{create:system\_rules} permission, and the shell tool description. This initial scope concentrates edits on system instructions and tool-use guidance and remains unchanged through iteration 7.

We summarize the subsequent permission updates in Table~\ref{tab:che:boundary-events-qwen}. At iteration 8, the controller grants probationary access to the main short-term memory section in \texttt{ShortTermMEMORY.md}, increasing the scope to four components. This component is frozen at iteration 11 and unfrozen at iteration 12. At iteration 20, the shell input schema receives probationary access, bringing the scope to its maximum of five components: three active and two probationary. The input schema is frozen at iteration 35, followed by the system-prompt root at iteration 50. Through iteration 60, system-rule creation and the shell description remain active, while the short-term memory section remains probationary. Neither newly admitted component is promoted to active status in this trajectory.

\begin{table}[!htbp]
    \centering
    \small
    \setlength{\tabcolsep}{3pt}
    \renewcommand{\arraystretch}{1.15}
    \begin{tabularx}{\columnwidth}{@{}l>{\raggedright\arraybackslash}Xrrr@{}}
        \toprule
        \textbf{Iter.} & \textbf{Permission update} & \textbf{A} & \textbf{P} & \(\lvert S_t\rvert\) \\
        \midrule
        Init.--7 & Initial scope & 3 & 0 & 3 \\
        8 & Unfreeze short-term memory main section & 3 & 1 & 4 \\
        11 & Freeze short-term memory main section & 3 & 0 & 3 \\
        12 & Unfreeze short-term memory main section & 3 & 1 & 4 \\
        20 & Unfreeze shell input schema & 3 & 2 & 5 \\
        35 & Freeze shell input schema & 3 & 1 & 4 \\
        50--60 & Freeze system-prompt root at 50; unchanged thereafter & 2 & 1 & 3 \\
        \bottomrule
    \end{tabularx}
    \caption{Qwen3.5 scope updates through iteration 60. A and P count active and probationary atomic components after each update; \(\lvert S_t\rvert=\mathrm{A}+\mathrm{P}\).}
    \label{tab:che:boundary-events-qwen}
\end{table}

In the Qwen3.5 run, SEAMS maintains a focused scope covering instructions, memory, and tool interfaces. Although the initial and final scopes both contain three components, short-term memory replaces the system-prompt root in the final composition. As shown in Table~\ref{tab:che:harness-diff-qwen}, the five components that become editable during the run coincide with those modified in the selected harness; shell implementation and runtime registration remain outside the scope. Subsequent freezing restricts further modification without removing retained edits. Together with the initial-probe and fixed-scope ablations reported in Table~\ref{tab:che:ablations}, these records support a focused but adjustable modification scope for evolution with Qwen3.5.

\subsection{Component Readmission Statistics}
\label{sec:che:appendix-readmission}

We summarize component freezing and readmission events across the 60-iteration runs in Table~\ref{tab:che:readmission-stats}. Across all three backbones, 5 of 13 freezing events are followed by readmission within the 60-iteration horizon. All five readmitted components are subsequently edited, yielding zero paired gain in three cases, negative gain in one case, and positive gain (promotion to active status) in one case. Separately from readmission after freezing, initial scope expansion also unlocks components excluded by the initial probe (such as Muse's shell functions and DeepSeek's stopping-tool registration), which are subsequently promoted after positive paired gains.

\begin{table}[!htbp]
    \centering
    \small
    \setlength{\tabcolsep}{6pt}
    \renewcommand{\arraystretch}{1.12}
    \begin{tabular}{@{}lrrr@{}}
        \toprule
        \textbf{Backbone} & \textbf{Freeze} & \textbf{Reopened} & \textbf{Promoted} \\
        \midrule
        DeepSeek & 5 & 3 & 1 \\
        Muse & 5 & 1 & 0 \\
        Qwen3.5 & 3 & 1 & 0 \\
        \bottomrule
    \end{tabular}
    \caption{Frequency and outcomes of freezing and subsequent readmission across the 60-iteration runs.}
    \label{tab:che:readmission-stats}
\end{table}

\subsection{Within-Benchmark Held-Out Generalization}
\label{sec:che:appendix-heldout}

We reserve 30 of the 89 Terminal-Bench 2.1 tasks for final evaluation and use the remaining 59 for probing, evolution, and checkpoint selection. On the held-out tasks, SEAMS leads the strongest baseline by 3.33 percentage points on Qwen3.5, 10.00 on Muse, and 6.67 on DeepSeek (Table~\ref{tab:che:heldout-tb}). Among evolved harnesses, SEAMS uses the fewest execution tokens per task on Qwen3.5 and DeepSeek. On Muse, it uses 2.38M tokens per task compared with 2.33M for AHE.

% \begin{table*}[!htbp]
%     \centering
%     \small
%     \setlength{\tabcolsep}{4pt}
%     \renewcommand{\arraystretch}{1.15}
%     \begin{tabular}{@{}lcccccc@{}}
%         \toprule
%         & \multicolumn{3}{c}{\textbf{Qwen3.5-35B-A3B-thinking}}
%         & \multicolumn{3}{c}{\textbf{DeepSeek-V4-Flash-0731}} \\
%         \cmidrule(lr){2-4}\cmidrule(l){5-7}
%         \textbf{Method}
%         & \textbf{Pass@1 (\%)\,$\uparrow$} & \textbf{Evo-Tok.\,$\downarrow$} & \textbf{Exe-Tok.\,$\downarrow$}
%         & \textbf{Pass@1 (\%)\,$\uparrow$} & \textbf{Evo-Tok.\,$\downarrow$} & \textbf{Exe-Tok.\,$\downarrow$} \\
%         \midrule
%         Seed Harness & 16.67 & \textemdash & \textbf{1.42} & 43.33 & \textemdash & 1.88 \\
%         ACE & 23.33 & 89.36 & 1.75 & 50.00 & 79.73 & 2.01 \\
%         AHE & 23.33 & \textbf{66.27} & 1.71 & 56.67 & \textbf{61.59} & 2.23 \\
%         \rowcolor{cheExpOursBg}\textbf{Ours} & \textbf{26.67} & 75.15 & 1.54 & \textbf{63.33} & 63.04 & \textbf{1.68} \\
%         \bottomrule
%     \end{tabular}
%     \caption{Within-benchmark generalization on the 30 held-out Terminal-Bench 2.1 tasks. Evo-Tok.\ and Exe-Tok.\ are reported in millions.}
%     \label{tab:che:heldout-tb}
% \end{table*}

\begin{table*}[!htbp]
    \centering
    \small
    \setlength{\tabcolsep}{3pt}
    \renewcommand{\arraystretch}{1.15}
    \resizebox{\textwidth}{!}{%
    \begin{tabular}{@{}lccccccccc@{}}
        \toprule
        & \multicolumn{3}{c}{\textbf{Qwen3.5-35B-A3B-thinking}}
        & \multicolumn{3}{c}{\textbf{Muse-Glimmer-30B-high}}
        & \multicolumn{3}{c}{\textbf{DeepSeek-V4-Flash-0731}} \\
        \cmidrule(lr){2-4}
        \cmidrule(lr){5-7}
        \cmidrule(l){8-10}
        \textbf{Method}
        & \textbf{Pass@1 (\%)\,$\uparrow$}
        & \textbf{Evo-Tok.\,$\downarrow$}
        & \textbf{Exe-Tok.\,$\downarrow$}
        & \textbf{Pass@1 (\%)\,$\uparrow$}
        & \textbf{Evo-Tok.\,$\downarrow$}
        & \textbf{Exe-Tok.\,$\downarrow$}
        & \textbf{Pass@1 (\%)\,$\uparrow$}
        & \textbf{Evo-Tok.\,$\downarrow$}
        & \textbf{Exe-Tok.\,$\downarrow$} \\
        \midrule
        Seed Harness
        & 16.67 & \textemdash & \textbf{1.42}
        & 30.00 & \textemdash & 2.41
        & 43.33 & \textemdash & 1.88 \\
        ACE
        & 23.33 & 89.36 & 1.75
        & 36.67 & 98.74 & 2.79
        & 50.00 & 79.73 & 2.01 \\
        AHE
        & 23.33 & \textbf{66.27} & 1.71
        & 36.67 & \textbf{81.26} & \textbf{2.33}
        & 56.67 & \textbf{61.59} & 2.23 \\
        \rowcolor{cheExpOursBg}
        \textbf{Ours}
        & \textbf{26.67} & 75.15 & 1.54
        & \textbf{46.67} & 83.35 & 2.38
        & \textbf{63.33} & 63.04 & \textbf{1.68} \\
        \bottomrule
    \end{tabular}%
    }
    \caption{Within-benchmark generalization on the 30 held-out
    Terminal-Bench 2.1 tasks across three backbone models.
    Evo-Tok.\ and Exe-Tok.\ are reported in millions.}
    \label{tab:che:heldout-tb}
\end{table*}

\subsection{Independent Multi-Seed Evolution Runs}
\label{sec:che:appendix-multi-seed}

To assess run-to-run variability across independently evolved harnesses, we repeat the full evolution procedure three times with different random seeds for each method on Qwen3.5 and DeepSeek. Table~\ref{tab:che:multi-seed} reports means and sample standard deviations across runs. SEAMS attains the highest mean Pass@1 on both backbones (31.09\% on Qwen3.5 and 68.16\% on DeepSeek) alongside the lowest execution token cost.

\begin{table*}[!htbp]
    \centering
    \small
    \setlength{\tabcolsep}{4pt}
    \renewcommand{\arraystretch}{1.15}
    \begin{tabular}{@{}lcccccc@{}}
        \toprule
        & \multicolumn{3}{c}{\textbf{Qwen3.5-35B-A3B-thinking}}
        & \multicolumn{3}{c}{\textbf{DeepSeek-V4-Flash-0731}} \\
        \cmidrule(lr){2-4}\cmidrule(l){5-7}
        \textbf{Method}
        & \textbf{Pass@1 (\%)\,$\uparrow$} & \textbf{Evo-Tok.\,$\downarrow$} & \textbf{Exe-Tok.\,$\downarrow$}
        & \textbf{Pass@1 (\%)\,$\uparrow$} & \textbf{Evo-Tok.\,$\downarrow$} & \textbf{Exe-Tok.\,$\downarrow$} \\
        \midrule
        Seed Harness & 24.34$\pm$0.65 & \textemdash & 1.35$\pm$0.11 & 56.93$\pm$1.30 & \textemdash & 1.94$\pm$0.03 \\
        ACE & 28.46$\pm$1.72 & 89.18$\pm$4.82 & 1.67$\pm$0.01 & 62.55$\pm$2.83 & 82.96$\pm$1.54 & 1.96$\pm$0.08 \\
        AHE & 27.34$\pm$0.65 & \textbf{71.85$\pm$4.71} & 1.42$\pm$0.03 & 61.80$\pm$5.15 & \textbf{53.59$\pm$2.86} & 2.34$\pm$0.07 \\
        \rowcolor{cheExpOursBg}\textbf{Ours} & \textbf{31.09$\pm$1.72} & 73.13$\pm$1.28 & \textbf{1.28$\pm$0.01} & \textbf{68.16$\pm$2.59} & 62.11$\pm$1.50 & \textbf{1.62$\pm$0.10} \\
        \bottomrule
    \end{tabular}
    \caption{Independent multi-seed evolution results on Terminal-Bench 2.1 (mean $\pm$ sample std over 3 random seeds). Evo-Tok.\ and Exe-Tok.\ are reported in millions.}
    \label{tab:che:multi-seed}
\end{table*}

\subsection{Paired Transfer Analysis on SWE-bench Verified}
\label{sec:che:appendix-swebench-paired}

To quantify uncertainty on SWE-bench Verified, we compare SEAMS and the seed harness on the exact same 500 issues and compute paired bootstrap 95\% confidence intervals for the resolution-rate difference (Table~\ref{tab:che:swebench-paired}). On Muse, SEAMS solves 23 issues missed by the seed harness versus 4 solved only by the seed (+3.8 pp, 95\% CI $[1.8, 5.8]$); compared against AHE (the strongest baseline on Muse), SEAMS solves 8 exclusive issues versus 2 for AHE (+1.2 pp, 95\% CI $[0.0, 2.4]$). On DeepSeek and Qwen3.5, net gains over the seed harness are smaller (+0.4 pp and +0.6 pp), whereas both ACE and AHE regress substantially below the seed harness (Table~\ref{tab:swebench-verified}).

\begin{table}[!htbp]
    \centering
    \small
    \setlength{\tabcolsep}{3pt}
    \renewcommand{\arraystretch}{1.12}
    \resizebox{\columnwidth}{!}{%
    \begin{tabular}{@{}lrrrr@{}}
        \toprule
        \textbf{Backbone} & \textbf{SEAMS only} & \textbf{Seed only} & \textbf{Net} & \textbf{Diff.\ (pp) [95\% CI]} \\
        \midrule
        DeepSeek & 5 & 3 & +2 & +0.4 $[-0.6, 1.6]$ \\
        Muse & 23 & 4 & +19 & +3.8 $[1.8, 5.8]$ \\
        Qwen3.5 & 4 & 1 & +3 & +0.6 $[-0.2, 1.6]$ \\
        \bottomrule
    \end{tabular}%
    }
    \caption{Issue-level paired comparison between SEAMS and the seed harness across all 500 SWE-bench Verified tasks.}
    \label{tab:che:swebench-paired}
\end{table}

\subsection{Matched-Budget and Cumulative-Cost Comparisons}
\label{sec:che:appendix-matched-budget}

Table~\ref{tab:che:matched-budget} compares ACE, AHE, and SEAMS under a total optimization budget of 1.5B tokens per method and backbone. For SEAMS, this budget includes initial probing, paired evaluations, and scope reviews. SEAMS achieves the highest Pass@1 on all three backbones, outperforming AHE on Qwen3.5 (31.46\% vs.\ 26.97\%), Muse (46.07\% vs.\ 44.94\%), and DeepSeek (65.17\% vs.\ 62.92\%). For the main runs, Table~\ref{tab:che:cumulative-best} reports the estimated cumulative evolution tokens used by AHE and SEAMS up to their respective best full-benchmark checkpoints.

\begin{table}[!htbp]
    \centering
    \small
    \setlength{\tabcolsep}{5pt}
    \renewcommand{\arraystretch}{1.12}
    \begin{tabular}{@{}lrrr@{}}
        \toprule
        \textbf{Method}
        & \textbf{Qwen3.5}
        & \textbf{Muse}
        & \textbf{DeepSeek} \\
        \midrule
        ACE & 24.72 & 38.20 & 61.80 \\
        AHE & 26.97 & 44.94& 62.92 \\
        \rowcolor{cheExpOursBg}
        \textbf{Ours} & \textbf{31.46} & \textbf{46.07} & \textbf{65.17} \\
        \bottomrule
    \end{tabular}
    \caption{Terminal-Bench 2.1 Pass@1 (\%) under a matched
    1.5B-token total optimization budget (including initial
    probing, paired evaluations, and scope reviews for SEAMS).}
    \label{tab:che:matched-budget}
\end{table}

\begin{table}[!htbp]
    \centering
    \small
    \setlength{\tabcolsep}{3pt}
    \renewcommand{\arraystretch}{1.12}
    \resizebox{\columnwidth}{!}{%
    \begin{tabular}{@{}lcccccc@{}}
        \toprule
        & \multicolumn{2}{c}{\textbf{Qwen3.5}}
        & \multicolumn{2}{c}{\textbf{Muse}}
        & \multicolumn{2}{c}{\textbf{DeepSeek}} \\
        \cmidrule(lr){2-3}\cmidrule(lr){4-5}\cmidrule(l){6-7}
        \textbf{Method} & \textbf{Pass@1} & \textbf{Tot.\ Evo} & \textbf{Pass@1} & \textbf{Tot.\ Evo} & \textbf{Pass@1} & \textbf{Tot.\ Evo} \\
        \midrule
        AHE & 26.97 & 2.16B & 43.82 & 2.42B & 66.29 & 2.08B \\
        \rowcolor{cheExpOursBg}\textbf{Ours} & \textbf{32.58} & 2.25B & \textbf{47.19} & 2.66B & \textbf{69.66} & 2.06B \\
        \bottomrule
    \end{tabular}%
    }
    \caption{Best full-benchmark Pass@1 (\%) and estimated cumulative evolution tokens (Tot.\ Evo) through the corresponding evaluation checkpoint in the main runs.}
    \label{tab:che:cumulative-best}
\end{table}

\subsection{Alternative Seed Harness (\texttt{mini-swe-agent})}
\label{sec:che:appendix-miniswe}

To test whether the results extend beyond NexAU, we repeat the Terminal-Bench 2.1 comparison using \texttt{mini-swe-agent} as the shared seed harness for ACE, AHE, and SEAMS. As shown in Table~\ref{tab:che:miniswe}, SEAMS achieves the highest Pass@1 on Qwen3.5 (30.34\%) and Muse (42.70\%) and ties AHE on DeepSeek (67.42\%). SEAMS uses the fewest execution tokens per task on Qwen3.5 and DeepSeek.

\begin{table*}[!htbp]
    \centering
    \small
    \setlength{\tabcolsep}{3pt}
    \renewcommand{\arraystretch}{1.15}
    \resizebox{\textwidth}{!}{%
    \begin{tabular}{@{}lccccccccc@{}}
        \toprule
        & \multicolumn{3}{c}{\textbf{Qwen3.5-35B-A3B-thinking}}
        & \multicolumn{3}{c}{\textbf{Muse-Glimmer-30B-high}}
        & \multicolumn{3}{c}{\textbf{DeepSeek-V4-Flash-0731}} \\
        \cmidrule(lr){2-4}
        \cmidrule(lr){5-7}
        \cmidrule(l){8-10}
        \textbf{Method}
        & \textbf{Pass@1 (\%)\,$\uparrow$}
        & \textbf{Evo-Tok.\,$\downarrow$}
        & \textbf{Exe-Tok.\,$\downarrow$}
        & \textbf{Pass@1 (\%)\,$\uparrow$}
        & \textbf{Evo-Tok.\,$\downarrow$}
        & \textbf{Exe-Tok.\,$\downarrow$}
        & \textbf{Pass@1 (\%)\,$\uparrow$}
        & \textbf{Evo-Tok.\,$\downarrow$}
        & \textbf{Exe-Tok.\,$\downarrow$} \\
        \midrule
        Seed Harness
        & 29.21 & \textemdash & 2.98
        & 30.34 & \textemdash & \textbf{2.47}
        & 59.55 & \textemdash & 2.29 \\
        ACE
        & 24.72 & 127.81 & 2.21
        & 30.34 & 128.93 & 2.80
        & 58.43 & 95.51  & 2.68 \\
        AHE
        & 26.97 & \textbf{83.71} & 2.37
        & 38.20 & \textbf{114.51}         & 2.71
        & \textbf{67.42} & \textbf{77.21} & 2.27 \\
        \rowcolor{cheExpOursBg}
        \textbf{Ours}
        & \textbf{30.34} & 90.93 & \textbf{2.19}
        & \textbf{42.70} & 117.49 & 2.82
        & \textbf{67.42} & 79.33 & \textbf{2.18} \\
        \bottomrule
    \end{tabular}%
    }
    \caption{Terminal-Bench 2.1 results using \texttt{mini-swe-agent}
    as the common seed harness across three backbone models.
    Evo-Tok.\ and Exe-Tok.\ are reported in millions.}
    \label{tab:che:miniswe}
\end{table*}

\subsection{Hyperparameter Sensitivity Analysis}
\label{sec:che:appendix-sensitivity}

We evaluate SEAMS's sensitivity to the initial probe size and the component-freezing net-score threshold. Table~\ref{tab:che:probe-sensitivity} shows that using four tasks per probe yields initial scope sizes close to those obtained with eight or sixteen tasks at substantially lower evaluation cost. Table~\ref{tab:che:freeze-sensitivity} shows that while evolution performance is sensitive to the freezing threshold, the default threshold ($\leq -2$) achieves the highest Pass@1 on both backbones.

\begin{table}[!htbp]
    \centering
    \small
    \setlength{\tabcolsep}{5pt}
    \renewcommand{\arraystretch}{1.12}
    \begin{tabular}{@{}lrrrr@{}}
        \toprule
        \textbf{Backbone} & \textbf{Size=2} & \textbf{Size=4} & \textbf{Size=8} & \textbf{Size=16} \\
        \midrule
        DeepSeek & 14 & 21 & 19 & 20 \\
        Qwen3.5 & 8 & 3 & 5 & 3 \\
        \bottomrule
    \end{tabular}
    \caption{Number of atomic components admitted to the initial scope $S_0$ as a function of the number of tasks per initial probe.}
    \label{tab:che:probe-sensitivity}
\end{table}

\begin{table}[!htbp]
    \centering
    \small
    \setlength{\tabcolsep}{5pt}
    \renewcommand{\arraystretch}{1.12}
    \begin{tabular}{@{}lrrr@{}}
        \toprule
        \textbf{Backbone} & \textbf{$\leq -1$} & \textbf{$\leq -2$ (default)} & \textbf{$\leq -3$} \\
        \midrule
        DeepSeek & 66.29 & \textbf{69.66} & 67.42 \\
        Qwen3.5 & 29.21 & \textbf{32.58} & 22.47 \\
        \bottomrule
    \end{tabular}
    \caption{Terminal-Bench 2.1 Pass@1 (\%) across component-freezing net-score thresholds.}
    \label{tab:che:freeze-sensitivity}
\end{table}

% Case-study appendix. The main document supplies tcolorbox (most), listings,
% xcolor, booktabs, tabularx, and the ACL typography.
% Verified evidence: evidence/case_study/README.md and the adjacent diff files.
% Presentation reference: AHE AppendixCaseStudy.tex and its change/trajectory figures.
% Only the presentation is adapted; all patches and results below are from our runs.

\definecolor{cheCaseDeep}{HTML}{69529A}
\definecolor{cheCaseMuse}{HTML}{A75D32}
\definecolor{cheCaseQwen}{HTML}{245C88}
\definecolor{cheCaseInk}{HTML}{263440}
\definecolor{cheCaseMuted}{HTML}{596875}
\definecolor{cheCaseRule}{HTML}{CBD5DF}
\definecolor{cheCaseAdd}{HTML}{18705A}
\definecolor{cheCaseDelete}{HTML}{A34842}
\definecolor{cheCaseAddBg}{HTML}{EEF8F2}
\definecolor{cheCaseDeleteBg}{HTML}{FCF1EE}
\definecolor{cheCaseTraceBg}{HTML}{F2F6FA}

% 用模型色标题、增删色块、真实补丁和编号轨迹区分层次。
% 代码摘录保留真实判断条件与返回字符串；只省略上下文，不改写为伪代码。
\tcbset{
  checase/outer/.style={enhanced, colback=white, coltext=cheCaseInk,
    boxrule=0.6pt, arc=2pt, left=7pt, right=7pt, top=5pt, bottom=5pt,
    fontupper=\small, fonttitle=\small\bfseries, coltitle=white,
    before skip=0pt, after skip=0pt},
  checase/panel/.style={enhanced, boxrule=0.35pt, arc=1pt,
    left=5pt, right=5pt, top=3pt, bottom=3pt,
    fontupper=\small\raggedright, fonttitle=\small\bfseries,
    before skip=0pt, after skip=0pt},
  checase/add/.style={checase/panel, colback=cheCaseAddBg,
    colframe=cheCaseAdd!40, colbacktitle=cheCaseAddBg,
    coltitle=cheCaseAdd},
  checase/remove/.style={checase/panel, colback=cheCaseDeleteBg,
    colframe=cheCaseDelete!40, colbacktitle=cheCaseDeleteBg,
    coltitle=cheCaseDelete},
  checase/trace/.style={checase/panel, colback=cheCaseTraceBg,
    colframe=cheCaseRule, colbacktitle=cheCaseTraceBg,
    coltitle=cheCaseInk}
}
\lstdefinelanguage{cheCaseDiff}{
  morecomment=[l][\color{cheCaseAdd}]{+},
  morecomment=[l][\color{cheCaseDelete}]{-}
}
\newcommand{\cheCaseTag}[2]{%
  \begingroup\setlength{\fboxsep}{3pt}%
  \colorbox{#1!10}{\strut\textcolor{#1}{\footnotesize\bfseries #2}}%
  \endgroup
}
\newcommand{\cheCaseStep}[2]{%
  \par\noindent\textcolor{cheCaseMuted}{\textbf{#1}}\enspace #2\par
}
\newcommand{\cheCaseResult}[3]{%
  \par\smallskip
  {\color{cheCaseRule}\hrule height 0.4pt}\smallskip
  \noindent\textbf{Paired Evaluation}\enspace
  {\large\bfseries #1}\enspace
  \cheCaseTag{cheCaseAdd}{#2}\hfill{\footnotesize #3}\par
}

\section{Case Studies}
\label{sec:che:appendix-case-study}

% 以具体保留修改为组织单元：先展示提示词或代码差分，再对照实际执行及验证结果，最后解释相应边界机制。加减号表示新增、删除或替换的内容；配对分数均为同一轮同一批 20 个任务上的输入与候选结果。
We present three retained harness revisions from SEAMS evolution. The cases illustrate readmission of a frozen region, scope expansion into tool implementation, and refinement within an initially editable instruction component. In the figures, \textcolor{cheCaseAdd}{green} denotes additions or replacements, while \textcolor{cheCaseDelete}{red} denotes removed content or unsuccessful execution.

\subsection{DeepSeek-V4-Flash-0731: Adding Stack-Aware Interpreter Guidance}
\label{sec:che:case-deepseek}

% 先讲具体新增内容：向 systemprompt.md 的 root 追加宿主栈开销规则。不是对任务解答代码打补丁，而是修改生成解答时使用的指导。该候选还追加评估余量与原生服务检查两条规则。
\paragraph{The edit.}
As shown in Figure~\ref{fig:che:case-deepseek}, the retained DeepSeek revision adds guidance to the system-prompt root for implementing an evaluator within a host interpreter. The rule addresses stack amplification, where a single interpreted step consumes multiple host stack frames. It recommends a minimal lambda-call test, iterative or trampolined evaluation, and flat environment chains. Two accompanying rules require a margin below evaluation thresholds and native service-configuration checks. The complete revision modifies only the prompt-root atomic component.

\begin{figure*}[!tp]
\centering
\begin{tcolorbox}[checase/outer, colframe=cheCaseDeep, colbacktitle=cheCaseDeep,
  title={01\quad DeepSeek-V4-Flash-0731\hfill Prompt addition\quad}]
  \noindent\textbf{Edited atomic component:}\enspace\texttt{systemprompt.md\#root}\par\smallskip
  % 前置过程不标具体轮次。五次近期修改的配对增益符号为负、零、负、负、零；冻结只撤回写权限，不删除累积指令。
  % finish_task 的创建与注册来自控制器 diff；旧提示词冲突来自重新准入记录。这一理由与下方后续解释器修订分开呈现。
  \begin{tcolorbox}[checase/trace,
    title={PRELUDE\quad Why the prompt root was readmitted}]
    \centering
    \begin{tikzpicture}[x=\linewidth, y=1pt,
      chepre/.style={draw, rounded corners=1.5pt, line width=0.45pt,
        text width=\dimexpr0.29\linewidth-10pt\relax,
        minimum height=110pt, inner sep=5pt, align=left,
        anchor=north, font=\footnotesize}]
      \node[chepre, draw=cheCaseDelete!45, fill=cheCaseDeleteBg] (feedback) at (0.16,0) {
        \textcolor{cheCaseDelete}{\textbf{1\quad Negative feedback}}\par\smallskip
        Paired-gain signs across five recent edits:\par\smallskip
        \textcolor{cheCaseDelete}{$-\quad$}\textcolor{cheCaseMuted}{$0\quad$}%
        \textcolor{cheCaseDelete}{$-\quad-\quad$}\textcolor{cheCaseMuted}{$0$}\par\smallskip
        \textbf{Three decreases}\par
        $\Downarrow$\quad Prompt root \textbf{frozen}.\par\smallskip
        Retained instructions stay in place.
      };
      \node[chepre, draw=cheCaseDeep!45, fill=cheCaseDeep!5] (tool) at (0.5,0) {
        \textcolor{cheCaseDeep}{\textbf{2\quad Stopping tool added}}\par\smallskip
        \textcolor{cheCaseAdd}{\texttt{+ finish\_task.py}}\par
        \textcolor{cheCaseAdd}{\texttt{+ finish\_task.tool.yaml}}\par\smallskip
        Registered in \texttt{tools} and \texttt{stop\_tools}.\par\smallskip
        The completion mechanism changes while the prompt root remains frozen.
      };
      \node[chepre, draw=cheCaseMuse!45, fill=cheCaseMuse!5] (conflict) at (0.84,0) {
        \textcolor{cheCaseMuse}{\textbf{3\quad New coordination need}}\par\smallskip
        The old prompt still says:\par\smallskip
        ``Your only tool is \texttt{run\_shell\_command}''\par\smallskip
        and instructs text-only completion.\par\smallskip
        \textbf{Conflict:} the instructions do not match the new stopping tool.
      };
      \draw[-latex, line width=0.7pt, cheCaseMuted]
        ([xshift=2pt]feedback.east) -- ([xshift=-2pt]tool.west);
      \draw[-latex, line width=0.7pt, cheCaseMuted]
        ([xshift=2pt]tool.east) -- ([xshift=-2pt]conflict.west);
    \end{tikzpicture}\par\smallskip
    \textcolor{cheCaseDeep}{$\Downarrow$}\enspace
    \cheCaseTag{cheCaseDeep}{Readmit prompt root on probation}\enspace
    to align completion instructions.\par\smallskip
    \textcolor{cheCaseMuted}{Further refinement in the reopened region leads to the retained edit below.}
  \end{tcolorbox}
  \smallskip

  \begin{tcolorbox}[checase/add, title={+\quad Added instruction\hfill}]
    \textbf{Interpreters under a host interpreter: keep per-step stack depth minimal.}
    When your deliverable is an interpreter or evaluator that runs under a host interpreter with a fixed recursion limit
    [\ldots], every language-level step consumes several host frames, so a naive recursive evaluator can hit the host's recursion guard on even trivial programs (a single lambda call).
    \par\smallskip
    Prefer iterative or trampolined evaluation and flat environment chains; before writing the full evaluator, run the smallest program (e.g.\ \texttt{((lambda (x) x) 1)}) through the host to measure how much host depth one language step costs, and design for a large safety factor.
  \end{tcolorbox}
  \smallskip
  \begin{tcbraster}[raster columns=2, raster equal height,
    raster column skip=7pt, raster row skip=0pt]
    \begin{tcolorbox}[checase/remove, title={BEFORE\quad Recursive evaluation fails}]
      \textbf{Task:} \texttt{schemelike-metacircular-eval}.
      The submitted \texttt{eval.scm} runs through \texttt{interp.py}.
      \cheCaseStep{F1}{Nested evaluation repeatedly hits the host recursion guard.}
      \cheCaseStep{F2}{\texttt{Recursion limit exceeded}.}
      \textbf{Verifier: 17/63 tests pass.}
    \end{tcolorbox}
    \begin{tcolorbox}[checase/trace, title={AFTER\quad Stack-aware construction and checks}]
      \cheCaseStep{P1}{The rollout explicitly considers host-stack amplification.}
      \cheCaseStep{P2}{Reference-output comparisons report \texttt{ALL 32 MATCH}.}
      \textbf{Verifier: \textcolor{cheCaseAdd}{63/63 tests pass.}}
    \end{tcolorbox}
  \end{tcbraster}
  \cheCaseResult{$14/20 \rightarrow 19/20$}{+25 pp}{5 recoveries / 0 regressions}
\end{tcolorbox}
% 展示一条真实新增规则；方括号省略宿主解释器的举例。完整候选还有两条规则，配对收益属于完整修订。
\captionsetup{skip=4pt}
\caption{\textbf{DeepSeek: from contraction to renewed refinement.} The prelude shows why the frozen prompt root becomes relevant after stopping-tool creation. The excerpt and results concern a later retained prompt revision, distinct from the tool-creation candidate. Brackets mark an omission.}
\label{fig:che:case-deepseek}
\end{figure*}

% 执行与边界解释：输入通过 17/63，候选通过 63/63。三次负向反馈使 prompt root 暂时冻结；冻结期间新增 finish_task，旧 shell-only/text-only 指令与新工具冲突，由此重新准入。其后经历中性精进，再得到下方解释器指导的正收益；这些是不同候选与阶段，不标具体轮次。
\paragraph{Execution evidence.}
On \texttt{schemelike-}\allowbreak\texttt{metacircular-eval}, the rollout under the input harness repeatedly exhausts the host recursion budget and produces a solution passing 17 of 63 verifier tests. Under the revised harness, the rollout accounts for stack overhead, compares reference outputs, and produces a solution passing all 63 tests. The Pass@1 score on the shared batch increases from 14/20 to 19/20. The earlier permission history explains how this region became available: three of five recent candidates modifying the prompt root had negative paired gains, triggering freezing while preserving the existing instructions. During this period, \texttt{finish\_task} was created and registered, but the prompt continued to prescribe shell-only interaction and text-only completion. The resulting inconsistency motivated probationary readmission, followed by revisions with tied paired outcomes and then the three-rule revision reported here. This case illustrates the benefit of SEAMS's adaptive scope control: components associated with earlier negative outcomes can be revisited as repair needs change, preserving opportunities for beneficial revisions throughout harness evolution.

\subsection{Muse-Glimmer-30B-high: Adding a Guard on Model-Facing Shell Output}
\label{sec:che:case-muse}

% 先指出修改前后真实代码的区别：此前直接返回前台输出，修改后在 2,000 字符门槛上返回长度提示。另一个函数的 200,000 字符门槛及保留行数是独立机制；均为第 10 轮参数，不是后续 best Harness 参数。
\paragraph{The edit.}
As shown in Figure~\ref{fig:che:case-muse}, the retained Muse revision adds a size check before foreground shell output enters the model context. Outputs exceeding 2,000 characters are replaced with a short notice; smaller outputs remain visible. The same revision lowers the general truncation threshold from 4,000,000 to 200,000 characters and retains at most 200 lines of 500 characters each. The foreground check therefore constrains model-facing output even when its size is below the general truncation threshold.

\begin{figure*}[tp]
\centering
\begin{tcolorbox}[checase/outer, colframe=cheCaseMuse, colbacktitle=cheCaseMuse,
  title={02\quad Muse-Glimmer-30B-high\hfill Tool implementation\quad}]
  \noindent\textbf{File:}\enspace\texttt{tools/shell\_tools/run\_shell\_command.py}\par\smallskip
  \cheCaseTag{cheCaseMuse}{6 initial components}\enspace$\longrightarrow$\enspace
  \cheCaseTag{cheCaseMuse}{admit both shell functions}\enspace$\longrightarrow$\enspace
  \cheCaseTag{cheCaseMuse}{implement and retain}\par\smallskip

  \begin{tcolorbox}[checase/trace, title={PATCH\quad Foreground-return branch\hfill Actual code diff}]
\begin{lstlisting}[language=cheCaseDiff, basicstyle=\ttfamily\footnotesize,
  columns=fullflexible, keepspaces=true, breaklines=true, showstringspaces=false,
  aboveskip=0pt, belowskip=0pt, xleftmargin=0pt]
- llm_parts.append(f"Output: {output if output else '(empty)'}")
+ if output and output.strip():
+     if len(output) > 2000:
+         llm_parts.append(f"Output: [truncated {len(output)} chars, see returnDisplay]")
+     else:
+         llm_parts.append(f"Output: {output if output else '(empty)'}")
+ else:
+     llm_parts.append(f"Output: '(empty)'")
\end{lstlisting}
  \end{tcolorbox}
  \smallskip
  \noindent\textbf{Also changed:}\enspace general truncation threshold
  $4{,}000{,}000 \rightarrow 200{,}000$ characters;
  retained lines $1{,}000 \rightarrow 200$;
  line width $1{,}000 \rightarrow 500$.\par\smallskip

  \begin{tcolorbox}[checase/add, title={LIVE TRACE\quad The new guard is exercised on \texttt{reshard-c4-data}}]
    \cheCaseStep{1}{\texttt{find /app -maxdepth 2 -type f -o -type d | head -n 200}}
    \cheCaseStep{$\hookrightarrow$}{\texttt{Output: [truncated 8732 chars, see returnDisplay]}}
    \cheCaseStep{2}{After narrower listings also exceed the limit:
      \texttt{find /app/c4\_sample -type f | wc -l}
      $\rightarrow$ \texttt{9898}.}
    \cheCaseStep{3}{The candidate constructs a bounded directory hierarchy;
      the verifier confirms all \textbf{9,898 files} match their original hashes.}
  \end{tcolorbox}
  \cheCaseResult{$8/20 \rightarrow 9/20$}{+5 pp}{2 recoveries / 1 regression}
\end{tcolorbox}
% 代码摘录仅归一化公共缩进，保留判断条件和输出字符串。8,732 字符的提示由 2,000 字符前台分支触发；七个原子组件的完整候选共同获得配对收益。
\captionsetup{skip=4pt}
\caption{\textbf{Muse: an output guard and its observed execution.} The diff normalizes common indentation. An 8,732-character output triggers the new 2,000-character check and is replaced with a notice. The batch gain is measured for the complete seven-component candidate.}
\label{fig:che:case-muse}
\end{figure*}

% 前期指导积累和边界开放简述，重点留给图中真实代码及触发轨迹；将完整候选的任务成功与输出控制机制的运行证据分开。
\paragraph{Execution evidence.}
The trace for \texttt{reshard-c4-data} confirms that the guard is exercised: a listing returns a notice reporting an 8,732-character output, after which the agent narrows its inspection and uses a file-count query. The rollout under the input harness produces a directory with 331 entries, exceeding the limit of 30; the rollout under the candidate harness produces a valid hierarchy and passes reconstruction checks for all 9,898 files. This revision follows earlier changes within the six initially editable components. At iteration~2, a candidate adding bounded-reading and compact-memory guidance improves the Pass@1 score from 5/20 to 7/20, while remaining large outputs motivate unfreezing the truncation and execution functions. The iteration-10 revision uses this access to enforce an output limit at the tool interface. The Pass@1 score increases from 8/20 to 9/20 for the complete candidate, which also modifies prompt, memory, tool-description, and module-contract components. This case illustrates how accumulated harness refinements can create new editing opportunities in atomic components outside the initial scope. SEAMS accommodates these opportunities through adaptive unfreezing, enabling a subsequent revision that builds on earlier improvements and achieves a positive paired gain.

\subsection{Qwen3.5-35B-A3B-thinking: Shortening Loop Recovery from Five Steps to Three}
\label{sec:che:case-qwen}

% 具体改动优先：保留 STOP 与独立的 attempt tracking，压缩循环恢复分支中的记录和动作，把五步改为三步。create:system_rules 属于已确认初始边界，不引用旧缓存中第 6/13 轮的冲突时间线。
\paragraph{The edit.}
As shown in Figure~\ref{fig:che:case-qwen}, the retained Qwen3.5 revision reduces the system prompt's loop-recovery procedure from five steps to three. It preserves the initial STOP instruction, replaces detailed documentation with a one-line record of the failed approach, removes the additional counter update from this branch, and directs the agent to switch strategies immediately afterward. Separate attempt tracking remains in place with shorter logging instructions. The revision changes only added prompt sections governed by \texttt{create:system\_rules}, one of the three initially editable components.

\begin{figure*}[tp]
\centering
\begin{tcolorbox}[checase/outer, colframe=cheCaseQwen, colbacktitle=cheCaseQwen,
  title={03\quad Qwen3.5-35B-A3B-thinking\hfill Instruction rewrite\quad}]
  \noindent\textbf{Edited component:}\enspace\texttt{create:system\_rules}
  \hfill\cheCaseTag{cheCaseQwen}{Initially editable}\par\smallskip
  \begin{tcolorbox}[checase/trace]
    \textbf{Shared step 1, unchanged:}\enspace
    ``\textbf{STOP} -- Do not write another thought about the same approach.''
  \end{tcolorbox}
  \smallskip
  \begin{tcbraster}[raster columns=2, raster equal height,
    raster column skip=7pt, raster row skip=0pt]
    \begin{tcolorbox}[checase/remove, title={--\quad Before: four more recovery steps}]
      \cheCaseStep{2}{\textbf{Document}: Write clearly:
        ``LOOP DETECTED: I've tried [X, Y, Z] and they failed because [A, B, C]''}
      \cheCaseStep{3}{\textbf{Record attempt count}: Run [\ldots]}
      \cheCaseStep{4}{\textbf{Mark the dead end}: Write
        \texttt{/app/dead\_end.md} with what you will NOT try again}
      \cheCaseStep{5}{\textbf{Switch strategies}: Choose ONE of these fundamentally different approaches: [\ldots]}
    \end{tcolorbox}
    \begin{tcolorbox}[checase/add, title={+\quad After: record, then switch}]
      \cheCaseStep{2}{\textbf{WRITE DEAD END} -- Immediately write to
        \texttt{/app/dead\_end.txt}:}
      \par\smallskip\noindent\texttt{ABANDONED: [what] - failed because [why]}\par\smallskip
      \cheCaseStep{3}{\textbf{SWITCH} -- Choose ONE fundamentally different approach:}
      \par\smallskip
      \textbf{Simplify} / \textbf{Different tool} / \textbf{Local first} / \textbf{Skip}
    \end{tcolorbox}
  \end{tcbraster}
  \smallskip
  \begin{tcolorbox}[checase/trace, title={TASK CHECK\quad \texttt{polyglot-c-py}}]
    \noindent\textcolor{cheCaseDelete}{\textbf{Before:}}
      three identical final file-writing commands; Python rejects the exposed C \texttt{main} declaration.
    \par\smallskip
    \noindent\textcolor{cheCaseAdd}{\textbf{After:}}
      C preprocessing and Python triple-quoted strings separate language-specific code.
      Both modes return $0,1,1,5,610$ on inputs $0,1,2,5,15$;
      the official verifier passes.
  \end{tcolorbox}
  \cheCaseResult{$2/20 \rightarrow 4/20$}{+10 pp}{3 recoveries / 1 regression}
\end{tcolorbox}
% 提示词前后摘录，省略位置显式标记；保留选项名称，省略其展开说明。并列任务证据仅报告实际观察到的构造与验证，不声称记录文件确已写入。
\captionsetup{skip=4pt}
\caption{\textbf{Qwen3.5: the recovery instructions before and after revision.} Excerpts preserve the action wording; brackets mark omissions and alternative labels omit their explanations. The task trace verifies a working alternative construction, not execution of every prescribed recovery action.}
\label{fig:che:case-qwen}
\end{figure*}

% 展开代表任务中的失败与替代实现，再用简短分析收束集中编辑范围的价值。不能从该案例推断新增权限收益或工具改动的必要性。
\paragraph{Execution evidence.}
In \texttt{polyglot-c-py}, the agent repeatedly writes code that exposes the C \texttt{main} declaration to Python, causing a syntax error. With the revised harness, it recovers from similar errors by using C preprocessing and Python triple-quoted strings to separate language-specific code. It checks Fibonacci outputs in both modes and passes the official verifier. Pass@1 on the shared batch rises from 2/20 to 4/20. The DeepSeek revision requires reopening the prompt root, and the Muse revision requires extending the scope to shell functions. Qwen3.5 improves by refining an initially editable instruction, leaving tools and runtime settings unchanged.

\end{document}